%% file: main.tex
\documentclass[11pt,a4paper]{article}
\PassOptionsToPackage{table}{xcolor}
\usepackage{polyu-vclab}
\usepackage[numbers,square,sort&compress]{natbib}
\usepackage{amsmath}
\usepackage{booktabs,tabularx}
\usepackage{listings}
\usepackage{xspace,xurl}
\usepackage{placeins,float,needspace}
\definecolor{citecolor}{HTML}{0071BC}
\definecolor{closedbg}{HTML}{FFFCE8}
\definecolor{openbg}{HTML}{EDF5FC}
\hypersetup{colorlinks=true,linkcolor=polyureddark,citecolor=citecolor}
\newcommand{\eg}{\emph{e.g.}\xspace}
\newcommand{\ie}{\emph{i.e.}\xspace}
\newcommand{\refdrop}[2]{%
  \shortstack[r]{#1\\[-1pt]{\scriptsize\textcolor{red!70!black}{($\downarrow$\,#2)}}}%
}

\input{vclab_frontmatter}

\begin{document}
\maketitleVCLab
\input{sec/0_abstract}
\input{figures/banner}
\clearpage
\input{sec/1_intro}
\input{sec/2_related_work}
\input{sec/3_method}
\input{sec/4_exp}

\input{sec/5_conclusion}


\FloatBarrier
\begingroup
\small
\setlength{\bibsep}{0.40\baselineskip plus 1pt}
\renewcommand{\bibsection}{\section*{\refname}\addcontentsline{toc}{section}{\refname}}
\bibliographystyle{iclr2027_conference}
\bibliography{main}
\endgroup

\clearpage
\appendix
\counterwithin{table}{section}
\counterwithin{figure}{section}
\counterwithin{equation}{section}
\renewcommand{\thetable}{\Alph{section}\arabic{table}}
\renewcommand{\thefigure}{\Alph{section}\arabic{figure}}
\renewcommand{\theequation}{\Alph{section}\arabic{equation}}
\input{sec/X_suppl}
\end{document}

%% file: vclab_frontmatter.tex
\setEyebrow{PolyU VCLab\,\textbullet\,Preprint 2026}
\papertitle{VRef-STG: Precise Spatio-Temporal Grounding with Visual Reference}
\paperauthors{%
  \normalsize\raggedright
  \makebox[\linewidth][s]{\mbox{Zeqing Wang\affilmark{1,2}\equalmark}\hfill \mbox{Xinyu Wei\affilmark{1,2}\equalmark}\hfill \mbox{Xuyang Liu\affilmark{1,2}}\hfill \mbox{Shihao Wang\affilmark{1}}\hfill \mbox{Kangrui Cen\affilmark{1,2}}\hfill \mbox{Bairui Li\affilmark{1,2}}\hfill \mbox{Lei Zhang\affilmark{1,2}\correspondmark}}%
}
\paperaffil{%
  \raggedright
  \mbox{\affilmark{1}\,The Hong Kong Polytechnic University}\quad
  \mbox{\affilmark{2}\,OPPO Research Institute}%
}
\papernotes{%
  \color{vclabinksoft}%
  \equalmark\,These authors contributed equally.\qquad
  \correspondmark\,Corresponding author.%
}
\paperbadges{%
  \raggedright
  \vclabbadgesolid{Homepage}{https://polyu-vclab.github.io/VRef-STG/}%
  \hspace{0.6em}%
  \vclabbadgesolid{Github}{https://github.com/PolyU-VCLab/VRef-STG}%
  \hspace{0.6em}%
  \vclabbadgesolid{VRef-STG-55K}{https://www.modelscope.cn/datasets/naptmn/VRef-STG-55K}%
  \hspace{0.6em}%
  \vclabbadgesolid{VRef-STG-Bench}{https://www.modelscope.cn/datasets/naptmn/VRef-STG-Bench}%
  \hspace{0.6em}%
  \vclabbadgesolid{VRef-STG-8B}{https://www.modelscope.cn/models/naptmn/VRef-STG-Qwen3-VL-8B}%
  \hspace{0.6em}%
  \vclabbadgesolid{VRef-STG-9B}{https://www.modelscope.cn/models/naptmn/VRef-STG-Qwen3.5-9B}%
}
\hypersetup{
  pdftitle={VRef-STG: Precise Spatio-Temporal Grounding with Visual Reference},
  pdfauthor={Zeqing Wang, Xinyu Wei, Xuyang Liu, Shihao Wang, Kangrui Cen, Bairui Li, Lei Zhang}
}
\renewenvironment{abstract}
  {\begin{vclabAbstract}\noindent\textbf{Abstract.}\;}
  {\end{vclabAbstract}}

%% file: sec/0_abstract.tex
\begin{abstract}
Existing video grounding methods mostly rely on textual descriptions to specify target entities. However, human subjects usually separate identity from intent: using an image to refer to the entity while using language to specify the intent.
Thus, we introduce Visual Reference-based Spatio-Temporal Grounding ({\textbf{VRef-STG}}), a task in which a reference image indicates the target entity and a textual query specifies the event of interest.
Given a video and the image-text inputs, the model needs to determine whether the referenced entity participates in the queried event and predict its temporal interval and spatial locations at the interval endpoints.
To enable learning and evaluation, we construct \textbf{VRef-STG-55K}, a training corpus featuring identity-preserving, pixel-disjoint reference images, and \textbf{VRef-STG-Bench}, a human-curated benchmark comprising 325 challenging positive cases with independently collected reference images, each paired with a negative case.
We then develop \textbf{VRef-STG-9B}, a 9B vision-language baseline model through supervised cold-start training followed by reinforcement learning with verifiable rewards (RLVR), complemented by systematic empirical analyses of reference modalities, sources, and transfer for VRef-STG.
On VRef-STG-Bench, VRef-STG-9B achieves the highest Joint Grounding Score (\textbf{JGS}), a newly proposed metric coupling temporal IoU with box IoU, yielding an 8.95\% relative improvement over the strongest proprietary model.
On OmniCompass, a recent benchmark including visual-reference-based STG, it surpasses all reported open-source models in TG mIoU (35.04) and SG mIoU (38.14) using up to 448 frames.

\end{abstract}

%% file: figures/banner.tex
\begin{figure}[!h]
    \centering
    \includegraphics[width=\linewidth]{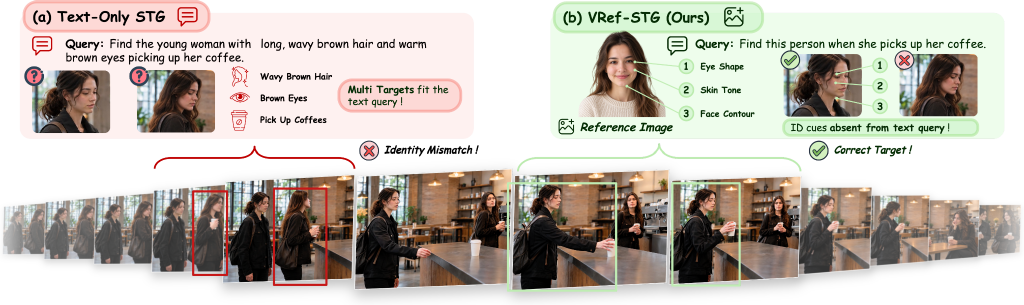}
    \caption{
        \textbf{Illustration of VRef-STG}.
        (a) Conventional text-driven STG requires the target identity to be conveyed through language, which can be cumbersome or ambiguous for appearance-dependent entities. (b) VRef-STG bridges this gap by allowing a visual reference to identify the target entity and a textual query to specify the event of interest. Given these inputs and a video, VRef-STG jointly localizes the target in spatial domain, and the event in time domain, requiring both identity correspondence and event consistency for a valid match.
    }
    \label{fig:banner}
\end{figure}

%% file: sec/1_intro.tex
\section{Introduction}
\label{sec:intro}
Video spatio-temporal grounding (Video-STG)~\citep{zhang2020does} aims to localize a query-relevant event in a video both temporally and spatially. Existing language-conditioned Video-STG methods~\citep{yang2022tubedetr,jin2022embracing,gu2024context,gu2025knowing} rely on textual queries to specify the target entity and the event of interest.
However, text queries can be ambiguous or insufficient for precise video grounding when identity-relevant visual details are difficult to express in language.
{For example, as illustrated in Fig.~\ref{fig:banner}, a description such as \textit{``a young woman with long, wavy brown hair''} matches both women, who pick up their coffee at different moments. This ambiguity can cause the model to select the wrong person and therefore the wrong event interval. An external reference image provides visual identity cues to distinguish the intended woman, while the textual query specifies the action of interest, allowing the model to localize the intended person's event in both time and space.}

Motivated by the need for visual references, prior work has explored their use in video localization and grounding. VQLoC~\citep{jiang2023single} and RELOCATE~\citep{khosla2025relocate} localize an object's last occurrence from an image query, without textual event constraints.
VGD-Agg~\citep{zheng2026id} and Video-Locator~\citep{huang2025identity} combine image and text queries to disambiguate target instances, but focus only on temporal localization.
OISA~\citep{ying2025towards} supports multimodal queries for full-video segmentation rather than event-interval grounding. Despite these efforts, existing visual-reference approaches do not fully support joint temporal and spatial localization of text query-specified events.
Meanwhile, recent work has explored to enhance video grounding capabilities in generalist vision-language-models (VLMs). TimeLens~\citep{zhang2026timelens} and VideoChat-R1~\citep{li2025videochatr1} investigate temporal grounding and tracking, while LLaVA-ST~\citep{li2025llava}, SpaceVLLM~\citep{wang2026spacevllm}, and STVG-o1~\citep{gu2025thinking} support text-conditioned spatio-temporal grounding.
Molmo2~\citep{clark2026molmo2} further supports native video pointing and tracking.
However, these methods primarily rely on textual descriptions to specify target identities.
Although generalist VLMs such as Qwen~\citep{qwen38flash} and Gemini~\citep{google2026gemini31pro} can accept reference images alongside textual queries, their performance remains limited, as shown in OmniCompass~\citep{liu2026omnicompass}.

\input{tabs/other-methods-drawback}

Beyond these capability gaps, existing visual-reference protocols also present a challenge.
Several methods derive reference images from the same recording or target event, preserving direct pixel-level correspondence between references and target videos.
Such protocols can \textit{reduce grounding to near-direct visual matching} without adequately testing cross-source identity association under variations in appearance, viewpoint, pose, and environment.
{As shown in Tab.~\ref{tab:other_methods_drawback}, existing methods exhibit limitations in visual reference protocols or joint grounding capabilities. Accordingly, we introduce Visual Reference-based Spatio-Temporal Grounding ({\textbf{VRef-STG}}), which uses pixel-disjoint visual references for entity identification and textual queries for spatio-temporal grounding.}

Concretely, VRef-STG takes an untrimmed target video, an external reference image, and a textual event query as input, aiming to determine whether the referenced entity participates in an event that matches the query and, if so, predict the event's temporal interval and the entity's bounding boxes at the interval endpoints. Unlike conventional text-query STG, this task requires the ability of cross-source identity association: the model must recognize the same entity across distinct visual observations and combine this identity information with the event semantics to achieve precise STG.
To support the learning and evaluation of this task, we first construct \textbf{VRef-STG-55K}, providing 55K training examples with textual event queries, spatio-temporal annotations, and identity-preserving, pixel-disjoint reference images. By eliminating direct pixel-level correspondence between references and target videos, the dataset encourages models to learn cross-source identity association rather than rely on direct visual matching.
We then introduce \textbf{VRef-STG-Bench}, a human-curated benchmark featuring 325 challenging positive cases with external reference images, each paired with a negative case in which the referenced entity is absent. The benchmark covers diverse appearances, viewpoints, poses, and environments, plus occlusions and distractors, enabling evaluation of grounding accuracy and false-match rejection.

With the constructed training dataset and inspired by recent advances in VLM-based video grounding~\citep{gu2025thinking,yang2025qwen3,comanici2025gemini,an2026llava,team2026qwen3}, we develop an end-to-end baseline VRef-STG model to directly predict grounding outputs.
Specifically, we first perform supervised fine-tuning (SFT) on VRef-STG-55K to establish initial grounding capabilities and ensure reliable output formatting~\citep{liu2023visual}, followed by sampling-based reinforcement learning with verifiable rewards (RLVR)~\citep{zhang2026timelens,guo2025deepseek,li2025videochatr1} to improve grounding performance. The resulting \textbf{VRef-STG-9B} achieves the highest Joint Grounding Score (JGS) on VRef-STG-Bench, outperforming the strongest proprietary baseline by \textbf{8.95\%}. It also outperforms all reported open-source models on both temporal and spatial grounding on OmniCompass-VL \citep{liu2026omnicompass}, a recently developed challenging benchmark for visual reference-based STG.

Our main contributions are summarized as follows:
\begin{itemize}
    \item We introduce \textbf{VRef-STG}, a new video task that jointly uses a visual reference and a textual event query for simultaneous temporal and spatial grounding.
    \item We construct \textbf{VRef-STG-55K}, a training corpus featuring identity-preserving, pixel-disjoint references, along with \textbf{VRef-STG-Bench}, a challenging benchmark with independently collected reference images, providing comprehensive resources for the VRef-STG task.
    \item We develop \textbf{VRef-STG-9B} via supervised cold-start and reinforcement learning, validating its strong grounding performance and the role of visual references.
\end{itemize}

%% file: tabs/other-methods-drawback.tex
\DeclareRobustCommand{\tblicon}[1]{%
    \raisebox{-0.15\height}{%
        \includegraphics[
            width=1.3em,
            height=1.3em,
            keepaspectratio
        ]{figures/#1.png}%
    }%
}

\DeclareRobustCommand{\inputicon}[1]{%
    \raisebox{-0.15\height}{%
        \includegraphics[
            width=1.3em,
            height=1.3em,
            keepaspectratio
        ]{figures/#1.png}%
    }%
}

\newcommand{\iconimage}{\inputicon{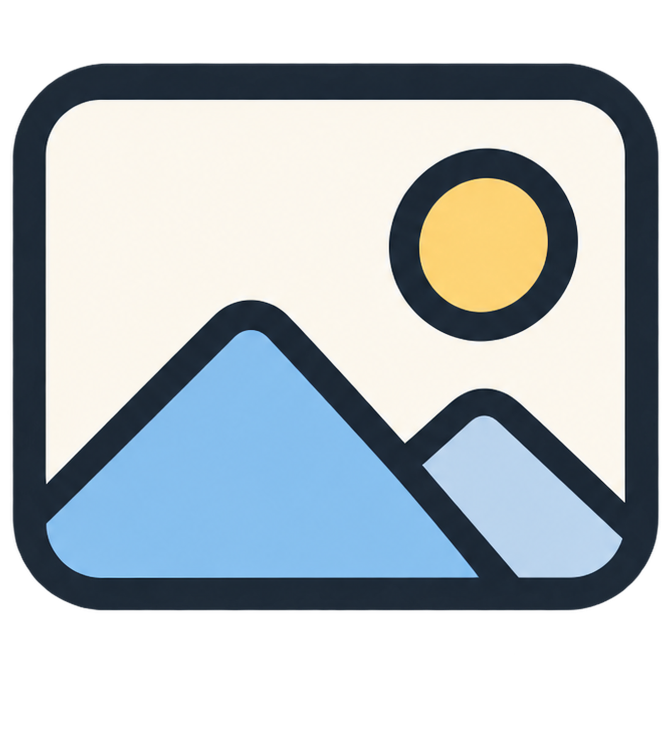}}
\newcommand{\icontext}{\inputicon{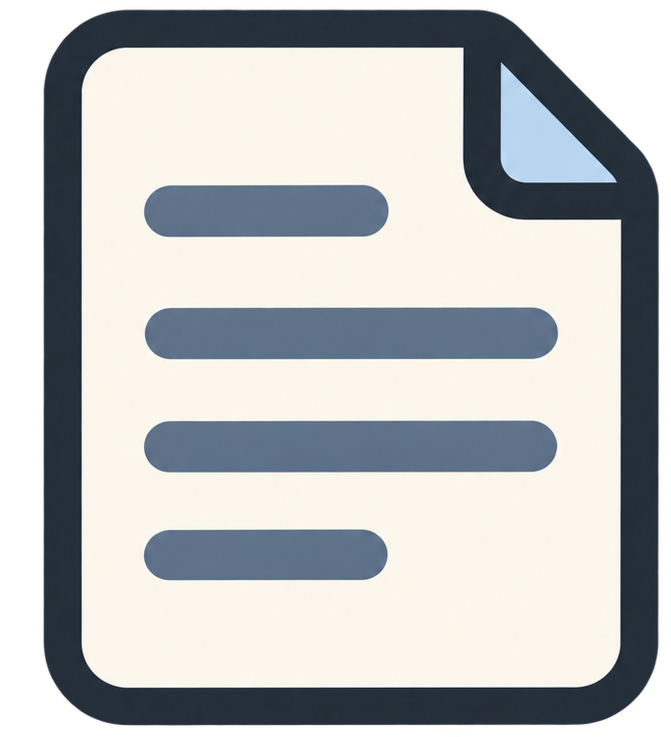}}

\newcommand{\iconimagetext}{%
    \iconimage
    \hspace{0.12em}%
    \raisebox{0.25em}{\small +}%
    \hspace{0.12em}%
    \icontext
}

\newcommand{\iconfull}{\tblicon{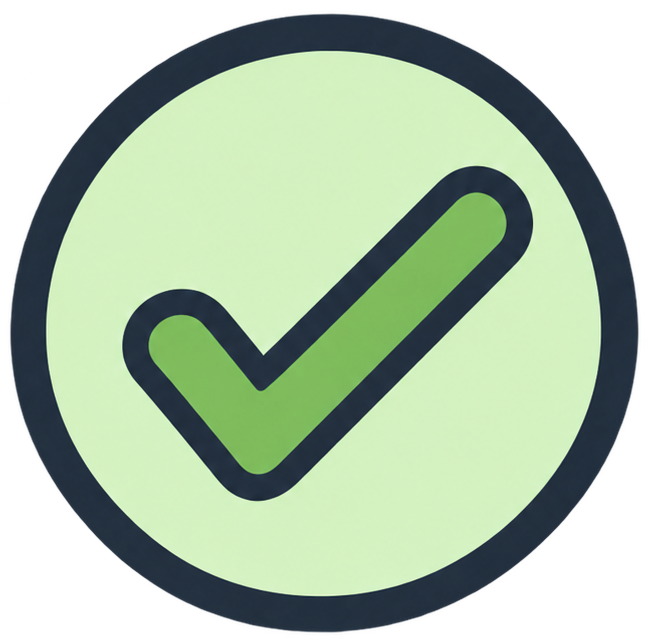}}
\newcommand{\iconhalf}{\tblicon{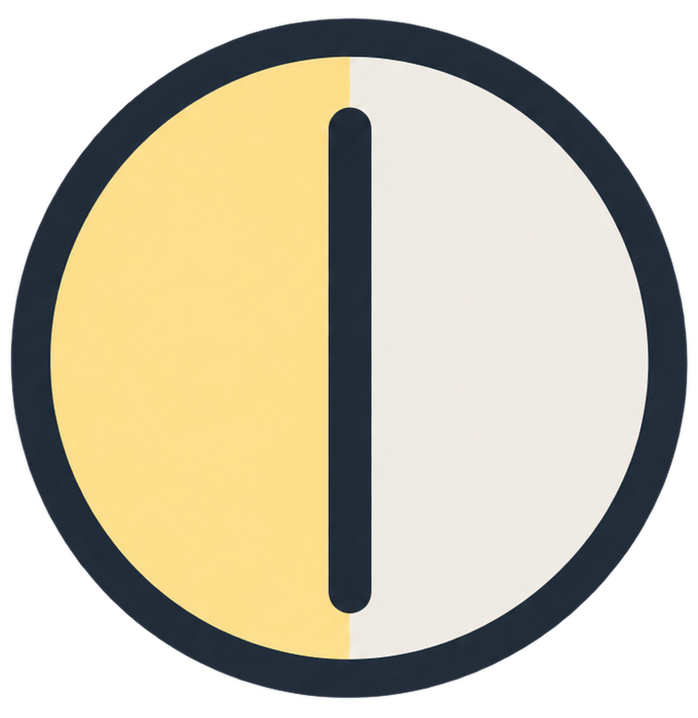}}
\newcommand{\iconzero}{\tblicon{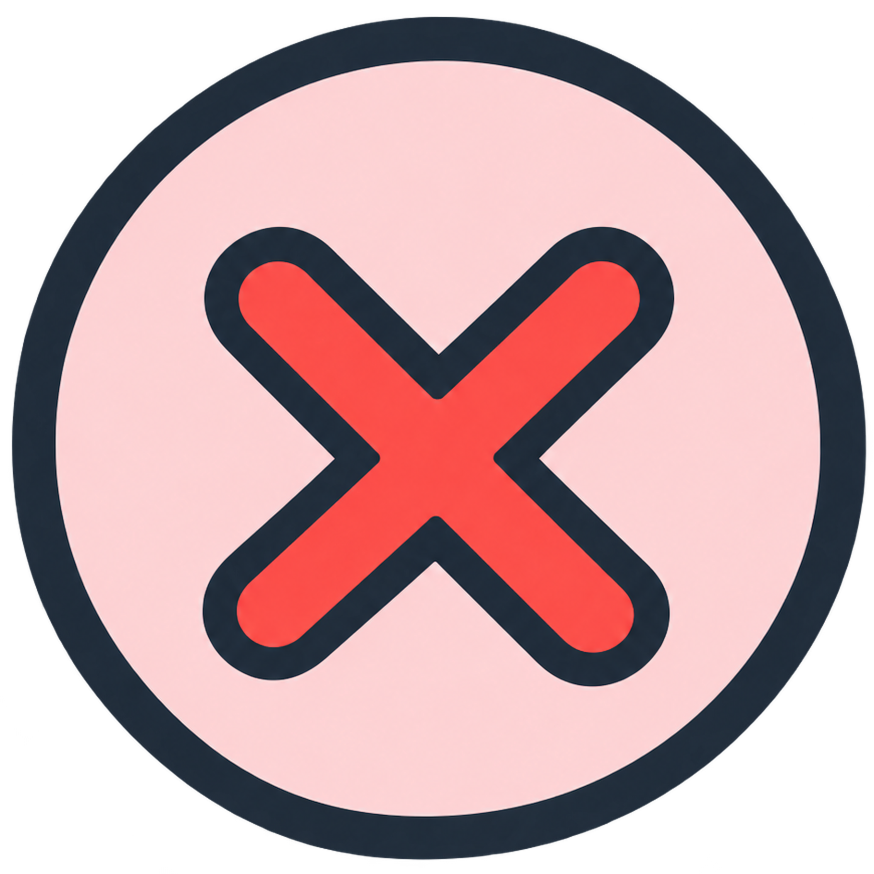}}

\begin{table}[b]
\captionsetup{skip=4pt}

\caption{
\textbf{Comparison of existing video grounding methods.}
Methods are compared in terms of Visual Reference (\textbf{V-Ref}),
Temporal Grounding (\textbf{TG}), Spatial Grounding (\textbf{SG}),
and joint grounding (\textbf{Joint}).
For \textbf{V-Ref}, \iconfull\ denotes pixel-disjoint visual references,
\iconhalf\ denotes references with direct visual correspondence,
such as same-recording crops, event crops, or face crops, and
\iconzero\ denotes no support for visual-reference input.
For \textbf{TG}, \iconfull\ denotes event-interval localization,
\iconhalf\ denotes weaker temporal localization, such as
last-occurrence localization, and \iconzero\ denotes no temporal output.
For \textbf{SG}, \iconfull\ denotes spatial localization outputs,
while \iconzero\ denotes no spatial output.
For \textbf{Joint}, \iconfull\ denotes simultaneous generation of
both temporal intervals and spatial locations in a single output
sequence for the same query, while \iconzero\ denotes otherwise.
In summary, \textbf{VRef-STG} is the first Video-STG task to combine pixel-disjoint
identity references with textual event queries for simultaneous
temporal and spatial grounding.
}

\label{tab:other_methods_drawback}
\centering
\small
\setlength{\tabcolsep}{3pt}
\renewcommand{\arraystretch}{1.0}

\begin{tabular*}{\columnwidth}
{@{\extracolsep{\fill}} l c c c c c @{}}
\toprule
\textbf{Method}
& \textbf{Query}
& \textbf{V-Ref}
& \textbf{TG}
& \textbf{SG}
& \textbf{Joint} \\
\midrule

\multicolumn{6}{c}{
    \textbf{\textit{Specialized Grounding Architectures}}
}\\[-1pt]
\midrule

VQLoC~\citep{jiang2023single}
& \iconimage & \iconhalf & \iconhalf & \iconfull & \iconzero \\

RELOCATE~\citep{khosla2025relocate}
& \iconimage & \iconhalf & \iconhalf & \iconfull & \iconzero \\

VGD-Agg~\citep{zheng2026id}
& \iconimagetext & \iconhalf & \iconfull & \iconzero & \iconzero \\

\midrule

\multicolumn{6}{c}{
    \textbf{\textit{VLM-based Grounding Methods}}
}\\[-1pt]
\midrule

LLaVA-ST~\citep{li2025llava}
& \icontext & \iconzero & \iconfull & \iconfull & \iconfull \\

SpaceVLLM~\citep{wang2026spacevllm}
& \icontext & \iconzero & \iconfull & \iconfull & \iconzero \\

VideoChat-R1~\citep{li2025videochatr1}
& \icontext & \iconzero & \iconfull & \iconfull & \iconzero \\

Video-Locator~\citep{huang2025identity}
& \iconimagetext & \iconhalf & \iconfull & \iconzero & \iconzero \\

OISA~\citep{ying2025towards}
& \iconimagetext & \iconfull & \iconzero & \iconfull & \iconzero \\

STVG-o1~\citep{gu2025thinking}
& \icontext & \iconzero & \iconfull & \iconfull & \iconfull \\

TimeLens~\citep{zhang2026timelens}
& \icontext & \iconzero & \iconfull & \iconzero & \iconzero \\

Molmo2~\citep{clark2026molmo2}
& \icontext & \iconzero & \iconhalf & \iconfull & \iconzero \\

\midrule

\textbf{VRef-STG (Ours)}
& \iconimagetext & \iconfull & \iconfull & \iconfull & \iconfull \\

\bottomrule
\end{tabular*}
\end{table}

%% file: sec/2_related_work.tex
\section{Related Work}
\label{related_work}

\noindent\textbf{Visual Information Retrieval and Grounding}.
Spatial grounding localizes image regions specified by language, with methods ranging from modular attention~\citep{yu2018mattnet} to text-conditioned detection and transformer-based regression~\citep{kamath2021mdetr,deng2021transvg}.
Temporal grounding instead localizes query-relevant intervals in videos, as studied by TALL~\citep{gao2017tall}, QVHighlights~\citep{lei2021detecting}, and QD-DETR~\citep{moon2023query}.
Recently, OVG-HQ~\citep{zeng2025ovg} explores temporal grounding with retrieved or generated visual queries, while ID-VTG~\citep{zheng2026id} combines reference images with text to disambiguate target instances. Although incorporating visual queries, these methods focus on temporal localization without predicting spatial bounding boxes.

STG jointly localizes a target in space and time.
VidSTG~\citep{zhang2020does} and HC-STVG~\citep{tang2021human} establish text-query benchmarks, with subsequent methods exploring transformer-based tube prediction~\citep{yang2022tubedetr}, static-dynamic cross-modal interaction~\citep{lin2022stvgformer}, spatio-temporal consistency~\citep{jin2022embracing}, instance context~\citep{gu2024context}, target-aware queries~\citep{gu2025knowing}, and weakly supervised curriculum learning~\citep{kumar2025contextual}.
Visual-query approaches address object localization in videos: Ego4D~\citep{grauman2022ego4d} localizes an object's last occurrence from an image query; VQLoC~\citep{jiang2023single} learns query-frame and frame-frame correspondences, while RELOCATE~\citep{khosla2025relocate} combines region matching with tracking. However, these methods localize the referenced object without textual event constraints.
Moreover, existing visual-query protocols use reference crops from the same recording or target event, allowing direct visual matching rather than robust cross-source identity association. In contrast, VRef-STG combines a pixel-disjoint reference image for target identification with a textual query for event specification, requiring both to jointly constrain STG.

\vspace{0.5em}

\noindent\textbf{Vision-Language Models for Retrieval and Grounding}.
Some VLM-based grounding approaches augment video reasoning with specialized perception tools.
They generate executable visual programs~\citep{suris2023vipergpt,Gupta2022VisProg}, coordinate spatial and temporal agents as in ASTG~\citep{zhao2026agentic}, or combine video reasoning with spatial grounding and tracking~\citep{seo2025pinpointing}.
While such pipelines enable iterative evidence inspection and prediction refinement, they can incur substantial inference overhead from external tools and repeated model calls.

Recent works improve grounding capabilities within generalist VLMs.
TimeLens~\citep{zhang2026timelens} studies data quality, timestamp representation, and reinforcement learning for temporal grounding, while VideoChat-R1~\citep{li2025videochatr1} explores reinforcement fine-tuning for temporal grounding and tracking.
Molmo2~\citep{clark2026molmo2} supports native video pointing and tracking, VideoMolmo~\citep{ahmad2025videomolmo} studies spatio-temporal pointing with mask-fusion trajectories, SPARROW~\citep{alansari2026sparrow} targets referential consistency, and STVG-o1~\citep{gu2025thinking} advances text-conditioned STG through bounding-box reasoning and geometry-aware rewards.
Despite these advances, existing methods fail to leverage an external, pixel-disjoint visual reference to identify the target entity with a textual query to specify the event.

Our VRef-STG fills this gap by equipping generalist VLMs via cold-start and reinforcement learning, while analyzing the role of visual references in our proposed task.

%% file: sec/3_method.tex
\section{Method}
\label{r_stg}

\subsection{Task Formulation}

We formulate \textbf{VRef-STG} as an instance-specific video grounding task conditioned on a visual reference and a textual event query. Given a video $V$ of duration $D$, a reference image $R$, and an event query $q$, the model determines whether an event involving the referenced entity satisfies the query and, if so, localizes it in time and space. The reference specifies \emph{which entity} to retrieve, while the query specifies \emph{which event or occurrence} to ground.
For a positive instance, the reference and query jointly identify a target event $G=(\tau,S)$, where $\tau=[t_s,t_e]$ ($0\leq t_s\leq t_e\leq D$) denotes the temporal interval, and $S=(b_s,b_e)$ contains the target's bounding boxes at the start and end frames, \ie,
\begin{equation}
f_{\theta}(V,R,q)=
\begin{cases}
(\hat{\tau},\hat{S}), & \text{if a matching event exists},\\
\varnothing, & \text{otherwise},
\end{cases}
\end{equation}
where $\hat{\tau}=[\hat{t}_s,\hat{t}_e]$ and $\hat{S}=(\hat{b}_s,\hat{b}_e)$ are the predicted interval and endpoint boxes. Since targets may be occluded mid-event (e.g., passing a doorway), anchoring boxes at boundary frames $(t_s,t_e)$ avoids interpolation noise while capturing event onset and completion. A no-match ($\varnothing$) indicates no event satisfies both identity and query.

\subsection{VRef-STG-55K \& VRef-STG-Bench}
\label{sec:data}

We first construct \textbf{VRef-STG-55K} by curating six grounding, tracking datasets into 54,844 examples (45,703 positives and 9,141 negatives; 5:1), each pairing a video, reference image, and event query with a grounded or no-match target. Our nine-step pipeline (\textbf{Appendix~\ref{app:data_construction}}) strips identity cues, extracts endpoint boxes, and synthesizes pixel-disjoint references verified via VLM checks and perceptual hashing to prevent identity drift.

We further construct \textbf{VRef-STG-Bench}, a human-curated benchmark of 325 positive cases (93 Web and 232 CG-Bench videos~\citep{chen2025cg}) with verified external or generated references, each paired with a negative that keeps the same reference and query but uses a distractor video without the referenced entity, testing whether models correctly reject unmatched cases rather than produce false positives. Source breakdowns, quality-control protocols, and statistics are detailed in \textbf{Appendix~\ref{appendix:detials_of_data}} (Secs.~\ref{app:data_construction}--\ref{app:data_statistics}).

\subsection{VRef-STG Model Training}
\label{sec:vref_stg_9b}

\begin{figure}[b]
    \centering
    \captionsetup{skip=4pt}
    \includegraphics[width=\textwidth]{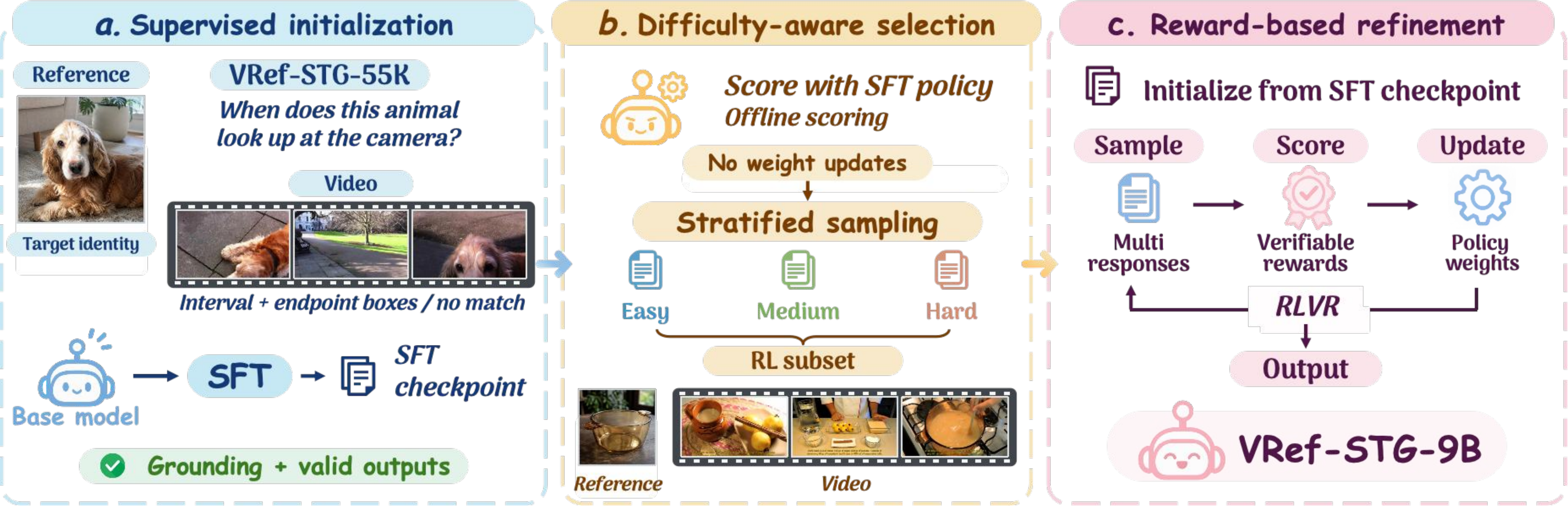}
    \caption{
        \textbf{Overview of the VRef-STG training pipeline.}
        \textbf{(a)} We first perform supervised cold-start training (SFT) on VRef-STG-55K to establish grounding capabilities and output-format adherence.
        \textbf{(b)} We then use the SFT checkpoint to score training samples offline, followed by stratified sampling across difficulty levels to construct a balanced RLVR subset without parameter updates.
        \textbf{(c)} RLVR finally refines the SFT policy through iterative sampling, reward evaluation, and policy updates, yielding our baseline model VRef-STG-9B.
    }
    \label{fig:vref_stg_training}
\end{figure}

\begin{figure}[t]
    \centering
    \captionsetup{skip=4pt}
    \includegraphics[width=\textwidth]{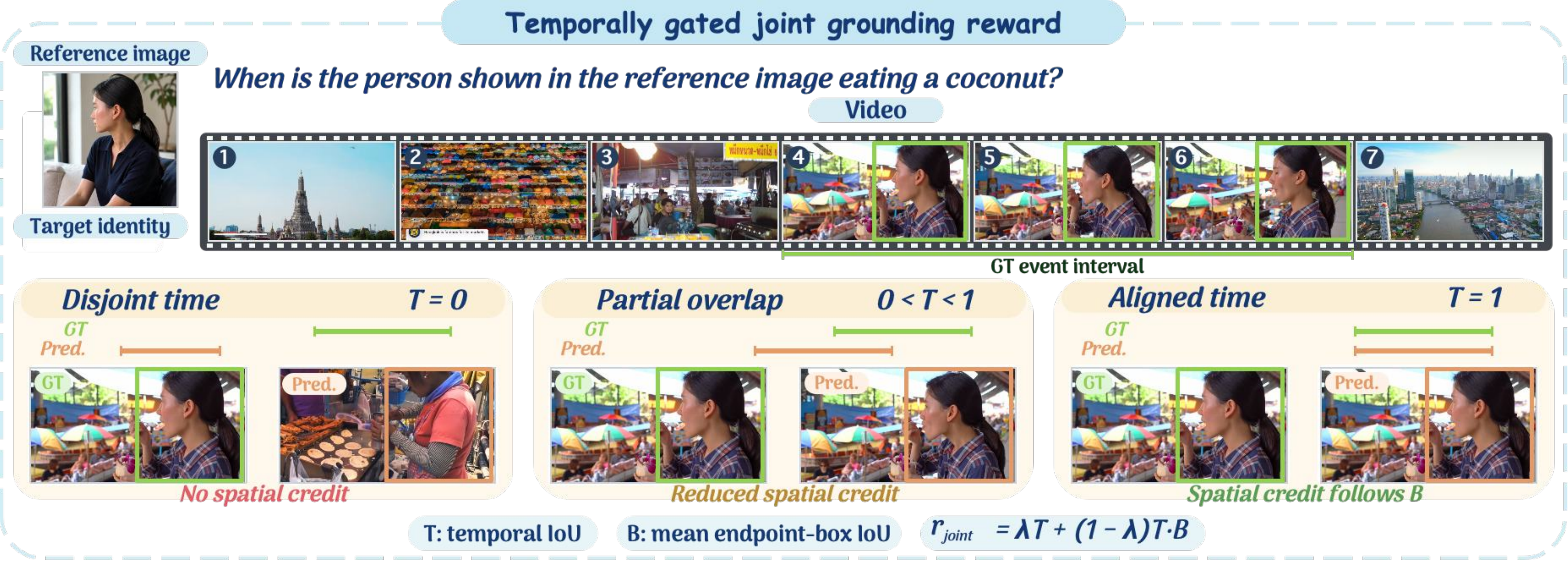}
    \caption{
        \textbf{Design of the temporally gated joint grounding reward.}
        For valid positive-sample predictions, the joint reward combines
        temporal overlap $T$ with temporally weighted endpoint-box
        accuracy $T \times B$, where $B$ denotes the mean endpoint-box IoU.
        Temporally disjoint predictions receive no spatial credit,
        partially overlapping intervals receive reduced spatial credit,
        and temporally aligned predictions receive spatial credit
        according to their endpoint-box accuracy.
        This design couples temporal and spatial localization during training.
    }
    \label{fig:vref_stg_reward}
\end{figure}

We train a generalist VLM for VRef-STG through supervised fine-tuning (SFT) followed by reinforcement learning with verifiable rewards (RLVR), as illustrated in Fig.~\ref{fig:vref_stg_training}.
Although annotated temporal intervals and endpoint boxes provide directly verifiable grounding targets, effective RLVR ensures the model generates valid outputs with informative grounding rewards.
We therefore first perform SFT on VRef-STG-55K as a cold-start stage to establish grounding capabilities and output-format adherence (Fig.~\ref{fig:vref_stg_training}(a)).
We then estimate sample difficulty by scoring the SFT policy offline and apply stratified sampling to construct an RL training subset (Fig.~\ref{fig:vref_stg_training}(b)). Unlike TimeLens~\citep{zhang2026timelens}, which scores samples using the base model, we use the SFT checkpoint because the base model has weak grounding performance and tends to generate near zero scores, obscuring differences in sample difficulty. We refine the SFT policy on the selected subset using a temporally gated joint grounding reward (Fig.~\ref{fig:vref_stg_training}(c) and Fig.~\ref{fig:vref_stg_reward}), which weights endpoint-box accuracy by temporal overlap to discourage spatial rewards for predictions that localize the target at the wrong time. We detail each stage below.

\vspace{0.5em}
\noindent\textbf{Supervised Cold Start.}
We perform SFT on VRef-STG-55K to initialize the grounding policy.
Let $x=(V,R,q)$ denote the input and $y$ the serialized target, which encodes either a temporal interval with two endpoint boxes or an explicit no-match response.
We optimize standard autoregressive negative log-likelihood:
\begin{equation}
    \mathcal{L}_{\mathrm{SFT}}(\theta)
    =-\mathbb{E}_{(x,y)\sim\mathcal{D}_{\mathrm{SFT}}}
    \left[\log p_{\theta}(y\mid x)\right].
\end{equation}
The resulting cold-start policy $\pi_{\mathrm{SFT}}$ initializes RLVR, enabling the model to generate well-formed rollouts with discriminative reward signals for video grounding quality.
\vspace{0.5em}

\noindent\textbf{Difficulty-aware Training Sample Selection.}
Sampling multiple rollouts for long-context video inputs makes RLVR over the full corpus computationally expensive.
Inspired by TimeLens~\citep{zhang2026timelens}, we estimate sample difficulty by evaluating the grounding quality of predictions generated by the cold-start policy offline, with lower scores indicating more challenging examples.
We then partition examples into difficulty strata and sample across strata to construct a computationally efficient RL subset with balanced difficulty coverage.
This offline stage requires no parameter updates, letting SFT use the full corpus while restricting RLVR updates to the selected subset.
\vspace{0.5em}

\noindent\textbf{Temporally Gated Joint Grounding Reward.}
In VRef-STG, endpoint boxes are tied to the predicted temporal boundaries, so spatial accuracy alone does not guarantee correct event localization.
A reward independently scoring temporal and spatial accuracy may assign spatial credit to coincidental box overlap even when the predicted interval is incorrect. To address this issue, we design a temporally gated joint grounding reward.
For a valid localization prediction on a positive example, let $\hat{\tau}=[\hat{t}_s,\hat{t}_e]$ and $(\hat{b}_s,\hat{b}_e)$ denote the predicted interval and endpoint boxes, respectively, and let $\tau$ and $(b_s,b_e)$ denote the corresponding ground-truth annotations. Temporal agreement is measured by temporal intersection over union (tIoU):
\begin{equation}
\label{eq:reward}
    T=\operatorname{tIoU}(\hat{\tau},\tau)
    =\frac{|\hat{\tau}\cap\tau|}{|\hat{\tau}\cup\tau|}.
\end{equation}
We measure endpoint-box accuracy as
$B_s=\operatorname{IoU}(\hat{b}_s,b_s)$ and
$B_e=\operatorname{IoU}(\hat{b}_e,b_e)$, and define
$B=(B_s+B_e)/2$.
The joint grounding reward is defined as:
\begin{equation}
\label{eq:joint-reward}
r_{\mathrm{joint}} = \lambda T + (1-\lambda)TB,
\end{equation}
where $\lambda\in(0,1)$ balances temporal accuracy and joint spatio-temporal accuracy.
As illustrated in Fig.~\ref{fig:vref_stg_reward}, the spatial term is gated by temporal overlap: when $T=0$, the joint reward is zero regardless of endpoint-box accuracy.
For $T>0$, better endpoint localization yields higher reward, while the temporal term preserves learning signals when spatial predictions are imperfect.
This soft coupling discourages coincidental spatial matches without requiring {both} temporal and spatial predictions to be accurate.
\vspace{0.5em}

\noindent\textbf{Reward-based Refinement.}
Starting from the cold-start policy $\pi_{\mathrm{SFT}}$, we sample multiple rollouts for each selected example and optimize the policy using verifiable rewards. For valid localization predictions on positive examples, $r_{\mathrm{joint}}$ measures joint temporal and spatial accuracy; misses and format errors receive $0$. For negatives, a strict 0/1 reward is used with $T$ and $B$ weights set to $0$: only the standard no-match sentence receives $1$, while false timestamps, boxes, or format errors receive $0$. This refinement equips VLMs with reference-conditioned grounding capabilities without modifying their architecture.

%% file: sec/4_exp.tex
\section{Experiments}
\label{sec:main_results}

\subsection{Experiments Setup}
\label{sec:exp_setup}

\noindent{\textbf{Implementation Details.}}
We mainly use Qwen3.5-9B~\citep{qwen35blog} as the backbone of VRef-STG-9B.
For SFT, we train on VRef-STG-55K for one epoch with learning rate  $10^{-5}$ and a cosine learning-rate schedule.
For RLVR, we train from the final SFT checkpoint on a 12K-sample mix of difficulty-stratified and long-video examples at $10^{-6}$.
Using GRPO, we sample 8 responses per training case, with both the temperature and top-$p$ set to 1.0.
The joint grounding reward uses $\lambda=0.7$ (Eq.~\ref{eq:joint-reward}).
We also train VRef-STG-8B based on Qwen3-VL-8B~\citep{yang2025qwen3} using the same training recipe.
\vspace{0.5em}

\noindent\textbf{Comparison Methods.}
We compare VRef-STG models against proprietary and open-source generalist VLMs, as well as grounding-specific VLMs. Proprietary baselines include Gemini-3.8-Flash~\citep{google2026gemini38flash}, Gemini-3.1-Pro-Preview~\citep{google2026gemini31pro}, Qwen3.8-Max~\citep{qwen38} / Flash~\citep{qwen38flash}, GPT-5.5~\citep{openai2026gpt55}, and GPT-5.6 variants Luna, Terra, and Sol~\citep{openai2026gpt56}.
Open-source baselines include Qwen3-VL-8B~\citep{yang2025qwen3}, Qwen3.5-4B and 9B~\citep{qwen35blog}, Qwen3.6-35B-A3B~\citep{qwen36_35b_a3b}, Qwen3.8-27B~\citep{qwen38} and Gemma-4-31B-it~\citep{team2026gemma}.
We also evaluate grounding-specific VLMs including TimeLens-8B~\citep{zhang2026timelens} and LLaVA-ST-Qwen2-7B~\citep{li2025llava}.
As their native interfaces differ from our task, we evaluate TimeLens on temporal grounding (TG) only and adapt LLaVA-ST by providing a textual caption of the reference image.
In Tab.~\ref{tab:main_res}, each baseline uses its maximum frame budget; protocols are in \textbf{Appendix~\ref{appendix:detials_of_evaluation}} (Sec.~\ref{appendix:video_input_setting}, Tab.~\ref{tab:main_frame_settings}).

\noindent\textbf{Evaluation Benchmarks and Metrics.}
We evaluate VRef-STG-9B and VRef-STG-8B on VRef-STG-Bench and OmniCompass-VL~\citep{liu2026omnicompass}, a recent benchmark for visual-reference-based STG.

\noindent\hspace{1em}\textit{VRef-STG-Bench.}
We evaluate TG and SG on the positive subset. TG is measured by tIoU between predicted and ground-truth intervals, while SG is measured by bounding-box IoU at the two temporal endpoints. In Tab.~\ref{tab:main_res}, Spatial IoU Start, End, and Avg denote start-frame IoU, end-frame IoU, and their mean.

To measure joint spatio-temporal accuracy, we introduce the Joint Grounding Score (\textbf{JGS}). For each positive example $i$, we define $W_i=T_iB_i$, where $T_i$ is tIoU and $B_i$ is the mean endpoint-box IoU. JGS is the average of $W_i$ across positive examples, coupling spatial accuracy with temporal overlap. We define the VRef Score as $0.7\bar{T}+0.3\bar{W}$, where $\bar{T}$ and $\bar{W}$ are the mean tIoU and mean JGS, respectively. This score prioritizes temporal accuracy while incorporating temporally weighted spatial accuracy.
All metrics are percentages ($0\text{--}100$).

We also report Negative Accuracy (Neg Acc) on the negative subset, measuring the accuracy of no-match predictions when the referenced entity is absent in video. This metric complements positive-subset localization scores by assessing the model's ability to reject absent targets.

\noindent\hspace{1em}\textit{OmniCompass-VL.}
We evaluate TG and SG under the benchmark's \textit{\{Text+Image\}} setting, following its official protocol and reporting TG mIoU and SG mIoU.
For SG, the official protocol likewise scores interval endpoint boxes; we use the supplied temporal interval rather than the model's TG prediction. Since the compared models differ in their maximum supported frame counts, we evaluate our models at 32, 64, 128, and 448 frames (448 matches the training configuration), covering both same-frame-count comparison and our method's maximum frame budget. We retain the published results of compared methods under their original settings and report ours across all four budgets.

\subsection{Main Results}
\label{sec:results}

\noindent\textbf{Evaluation on VRef-STG-Bench.}
As shown in Tab.~\ref{tab:main_res}, VRef-STG-9B and VRef-STG-8B rank first and second in JGS among the evaluated models, achieving 30.57 and 29.37, respectively, both surpassing the strongest proprietary baseline, Gemini-3.8-Flash (28.06). VRef-STG-9B achieves the highest VRef Score of 47.58, slightly surpassing the strongest proprietary baseline, Qwen3.8-Flash (47.50), while VRef-STG-8B also performs competitively at 45.14. Both variants outperform the strongest open-source baseline, Qwen3.8-27B (43.29), on VRef Score. Their relative strengths differ: VRef-STG-8B achieves higher endpoint-box IoU, whereas VRef-STG-9B yields higher temporal IoU and VRef Score. This difference highlights the importance of evaluating temporal and spatial localization jointly rather than relying on either in isolation.
Performance also varies substantially across generalist VLMs, indicating that model scale alone does not determine grounding quality. Grounding specialists exhibit different limitations: TimeLens provides temporal localization but no spatial boxes, while LLaVA-ST achieves a VRef Score of only 17.62. These results highlight the need to adapt generalist VLMs for visual-reference-based STG through targeted multimodal training.

On the negative subset, VRef-STG-8B and VRef-STG-9B achieve Neg Acc scores of 100.00 and 99.69, respectively, while maintaining strong positive-subset localization performance. In contrast, TimeLens and LLaVA-ST achieve only 17.50 and 0.00, respectively. This disparity shows that localization performance on positive examples does not necessarily translate into reliable rejection of absent targets. Our results show that VRef-STG post-training supports accurate grounding while preserving the ability to reject unmatched queries.

\input{tabs/main_res}

\begin{figure}[t]
    \centering
    \includegraphics[width=\textwidth]{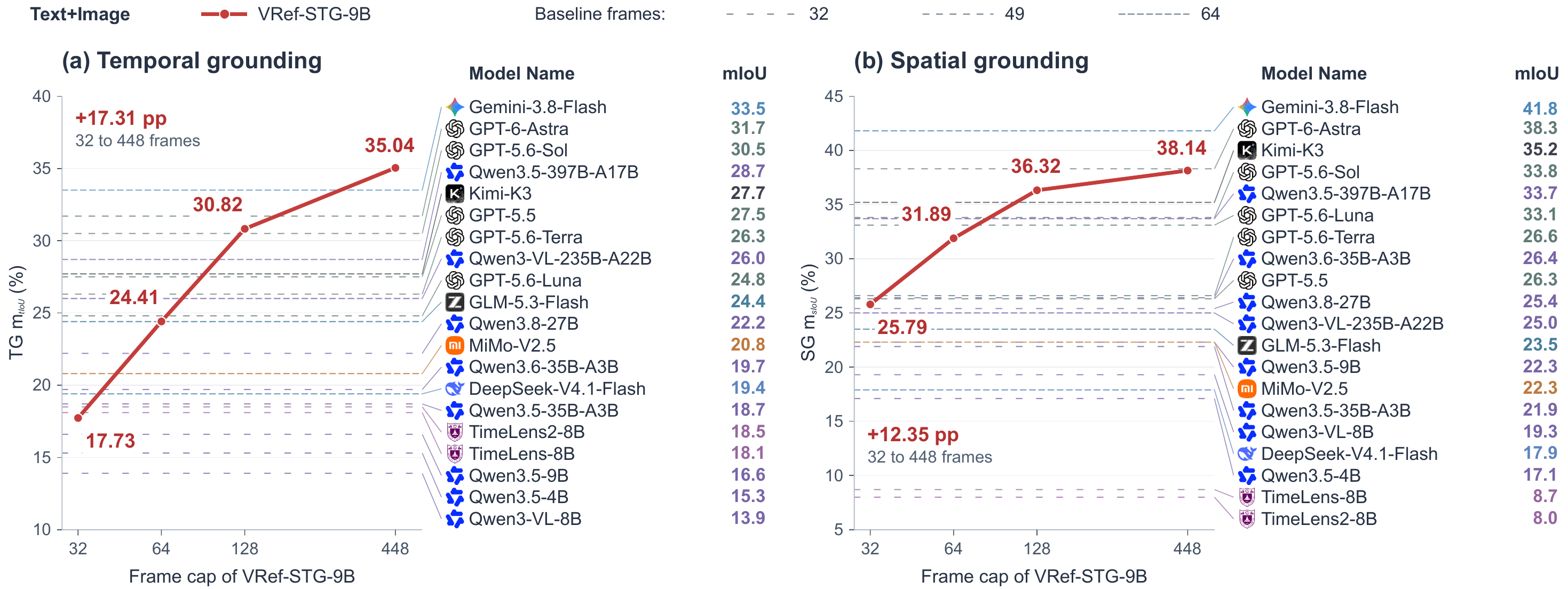}
    \caption{
    \textbf{Results on OmniCompass-VL.}
    Red curves show VRef-STG-9B with frame caps of 32, 64, 128, and 448 in the Text+Image setting.
    Horizontal lines mark baseline scores, covering five GPT models, Gemini-3.8-Flash, and various sizes of open-source models.
    Despite differences in training task, VRef-STG-9B surpasses some proprietary models in SG at comparable frame budgets and outperforms similarly sized open-source models in TG and SG at the same 32-frame budget.
    Additional comparisons are provided in \textbf{Appendix~\ref{appendix:omnicompass}}.
    }
    \label{fig:omnicompass_frames}
\end{figure}

\noindent\textbf{Evaluation on OmniCompass-VL.}
As shown in Fig.~\ref{fig:omnicompass_frames}, increasing the frame budget consistently improves both TG and SG performance.
With 448 frames, VRef-STG-9B achieves 35.04\% TG mIoU and 38.14\% SG mIoU, surpassing all reported open-source models on both metrics.
Its TG mIoU also exceeds all reported proprietary baselines, while its SG mIoU is comparable to GPT-6-Astra (38.3\%) and surpasses Gemini-3.1-Pro (37.3\%) and all reported GPT-5 variants.
With 128 frames, VRef-STG-9B reaches 30.82\% TG mIoU and 36.32\% SG mIoU, exceeding the published 64-frame results of all seven large open-source models, including Qwen3.5-397B-A17B and Qwen3-VL-235B-A22B.
Under the same 64-frame budget, our model achieves 24.41\% TG mIoU and 31.89\% SG mIoU, while Qwen3-VL-235B-A22B achieves 26.0\% and 25.0\%, respectively.
Thus, despite its substantially smaller size, VRef-STG-9B achieves stronger spatial grounding while remaining competitive in temporal grounding.
Even with only 32 frames, it obtains 17.73\% TG mIoU and 25.79\% SG mIoU, outperforming  models of similar size like Qwen3-VL-8B and Qwen3.5-9B.
Additional comparisons on OmniCompass-VL are provided in \textbf{Appendix~\ref{appendix:omnicompass}}.

\begin{figure}[t]
    \centering
    \includegraphics[width=0.99\textwidth]{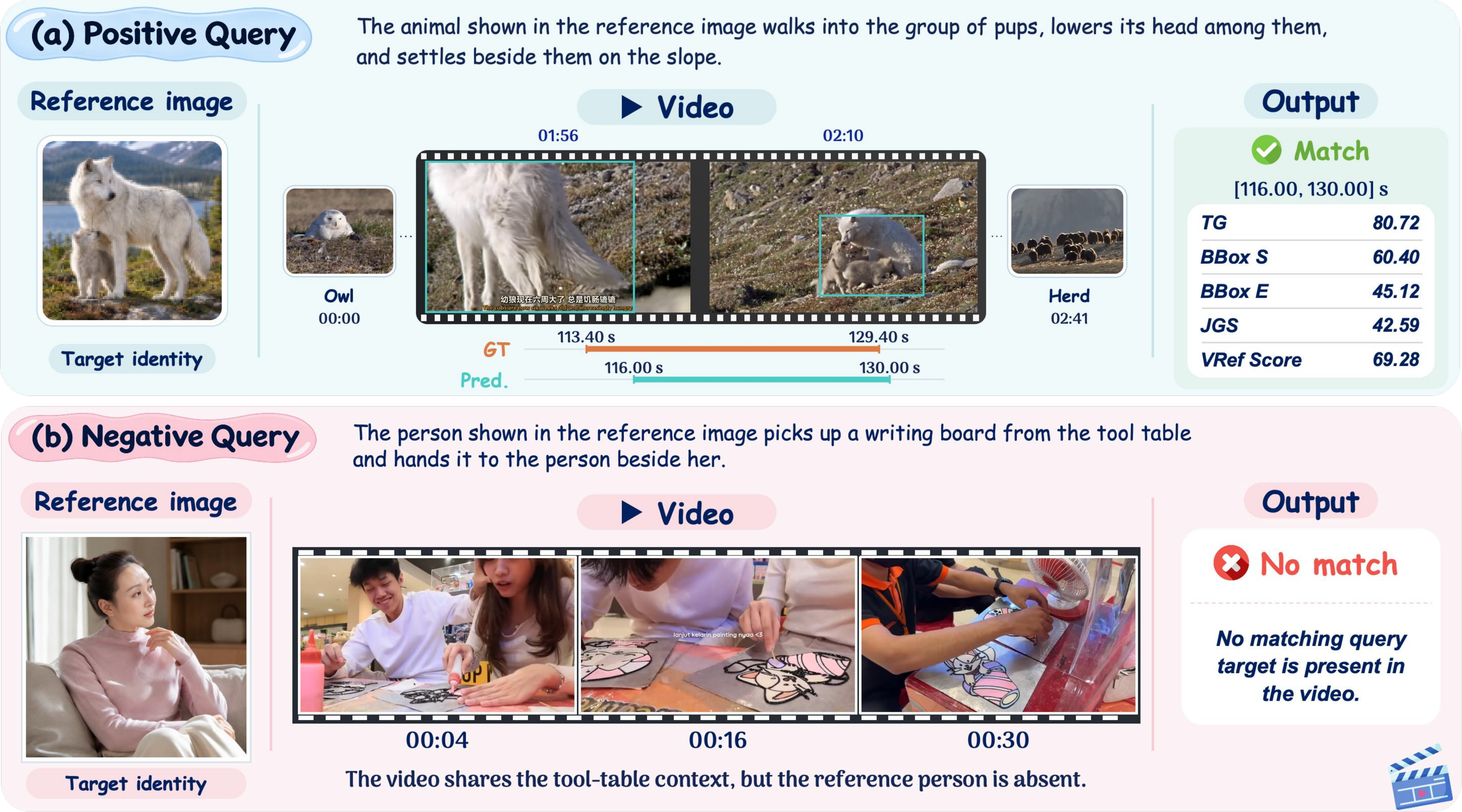}
    \caption{
    \textbf{Qualitative examples of VRef-STG-9B.}
    (a) Positive sample: the reference image specifies the target wolf, while the query describes the event to localize.
    {(b) Negative sample: despite the matching workbench setting and similar person clothing, the video does not contain the specific person depicted in the reference image.
    The model correctly returns a no-match response.}
    }
    \label{fig:case_study}
\end{figure}

\noindent\textbf{Case Study.}
Fig.~\ref{fig:case_study} illustrates a positive and a negative example in VRef-STG-Bench. In Fig.~\ref{fig:case_study}(a), the query asks VRef-STG-9B to localize the referenced animal as it ``approaches a group of pups, lowers its head, and settles beside them.''
The scene contains owls, herds, and other animals with overlapping coarse attributes, and nearby wolf pups add instance-level ambiguity.
The reference image identifies the target, while the query specifies the actions that define the event, so successful grounding requires both fine-grained identity association and accurate event understanding.
The example also shows why temporal and spatial grounding must be evaluated jointly. VRef-STG-9B predicts an event onset at 116.00\,s, 2.60\,s later than the ground-truth onset, yet achieves a start-box IoU of 60.40 due to the target's large spatial extent. Such high box overlap does not necessarily imply accurate event localization. By conditioning spatial credit on temporal overlap, our temporally gated reward more faithfully captures joint grounding quality.

In Fig.~\ref{fig:case_study}(b), the query describes the referenced person picking up a writing board from a tool table and handing it to the person beside her. Although the video contains other women wearing similar clothing at a similar tool-table setting, the specific person in the reference image is absent. VRef-STG-9B correctly returns a no-match response, demonstrating its ability to distinguish genuine identity correspondence from coarse appearance and contextual similarity.
More examples are provided in \textbf{Appendix~\ref{appendix:case_study}}.

\Needspace{4\baselineskip}
\subsection{Benefit to Text-Query STG}
\label{sec:discussion}

We investigate whether the constructed VRef-STG-55K data can benefit conventional text-query Video-STG.
We train Qwen3.5-9B~\citep{qwen35blog} and Qwen3-VL-8B \citep{yang2025qwen3} on VidSTG \citep{zhang2020does} alone and on VidSTG + VRef-STG-55K, respectively.
Both models are evaluated on the VidSTG test split.
As shown in Tab.~\ref{tab:vidstg_transfer}, training on VidSTG + VRef-STG-55K improves all four metrics for both backbones.
These results show that the proposed VRef-STG and its training data benefit conventional text-query STG.
We also analyze the value of visual references, including reference modality and training-reference construction, in \textbf{Appendix~\ref{appendix:more_disscussion}}.

%% file: tabs/main_res.tex
\newcommand{\medalicon}[1]{%
    \raisebox{-0.18\height}{%
        \includegraphics[height=0.95em,keepaspectratio]{figures/#1.png}%
    }%
}

\definecolor{rankgoldtext}{HTML}{8A4B08}
\definecolor{ranksilvertext}{HTML}{50657A}
\definecolor{rankbronzetext}{HTML}{8D7766}

\newcommand{\goldtext}[1]{%
    \textcolor{rankgoldtext}{\textbf{#1}}%
}
\newcommand{\silvertext}[1]{%
    \textcolor{ranksilvertext}{\textbf{#1}}%
}
\newcommand{\bronzetext}[1]{%
    \textcolor{rankbronzetext}{\textbf{#1}}%
}

\begin{table}[t]
    \captionsetup{skip=4pt}
    \caption{
        \textbf{Comparison with proprietary and open-source VLMs on
        VRef-STG-Bench and its negative subset.}
        Temporal IoU denotes temporal grounding quality.
        Spatial IoU Start, End, and Avg denote start-frame IoU,
        end-frame IoU, and their arithmetic mean, respectively.
        JGS is the mean per-example product of temporal IoU and mean
        endpoint-box IoU. VRef Score combines mean Temporal IoU and JGS
        with weights of 0.7 and 0.3, respectively. Neg Acc measures the
        accuracy of rejecting negative queries. Scores are reported as
        percentages, with higher values indicating better performance.
        Medal icons mark the top three distinct scores for JGS and VRef
        Score across all models; ties share the same rank.
        Bold indicates the best results within proprietary models and
        across open-source models, including ours, for the remaining
        metrics. Only outputs matching the required format are scored.
        ``--'' denotes unavailable metrics: TimeLens~\citep{zhang2026timelens} does not output
        spatial boxes, and LLaVA-ST~\citep{li2025llava} uses a caption generated from the
        reference image. Evaluation details are provided in
        \textbf{Appendix~\ref{appendix:detials_of_evaluation}}.
        }
    \label{tab:main_res}
    \centering
    \small
    \renewcommand{\arraystretch}{1.05}
    \setlength{\tabcolsep}{3pt}

    \begin{tabularx}{\linewidth}{@{}>{\raggedright\arraybackslash}X r r r r r r r @{}}
    \toprule
    \smash{\raisebox{-0.75em}{\textbf{Model}}}
    & \smash{\raisebox{-0.75em}{\textbf{Temporal IoU}}}
    & \multicolumn{3}{c}{\textbf{Spatial IoU}}
    & \smash{\raisebox{-0.75em}{\textbf{Neg Acc}}}
    & \multicolumn{2}{c}{\textbf{Overall Grounding}} \\
    \cmidrule(lr){3-5}
    \cmidrule(lr){7-8}
    & & \textbf{Start} & \textbf{End} & \textbf{Avg}
    & & \textbf{JGS} & \textbf{VRef Score} \\
    \midrule

    \rowcolor{closedbg}
    \multicolumn{8}{c}{\textbf{\textit{Proprietary VLMs}}} \\
    \midrule

Gemini-3.8-Flash~\citep{google2026gemini38flash}
    & 52.87 & 47.00 & 50.24 & 48.62
    & \textbf{100.00}
    & \medalicon{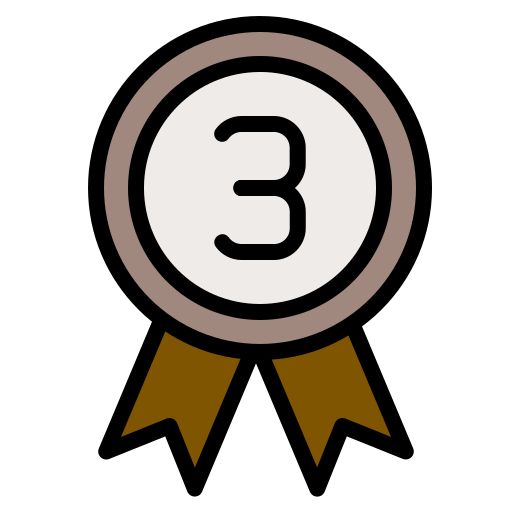}\,\bronzetext{28.06}
    & \medalicon{third}\,\bronzetext{45.42} \\

    Gemini-3.1-Pro-Preview~\citep{google2026gemini31pro}
    & 48.02 & \textbf{50.01} & 51.61 & \textbf{50.81}
    & 98.77
    & 25.58
    & 41.29 \\

    Qwen3.8-Max~\citep{qwen38}
    & 54.59 & 40.00 & 44.01 & 42.00
    & \textbf{100.00}
    & 23.69
    & 45.32 \\

    Qwen3.8-Flash~\citep{qwen38flash}
    & \textbf{57.03} & 41.99 & 44.24 & 43.12
    & 99.38
    & 25.24
    & \medalicon{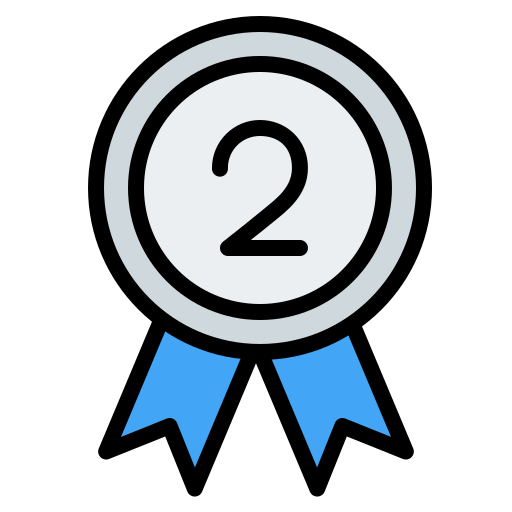}\,\silvertext{47.50} \\

    GPT-5.5~\citep{openai2026gpt55}
    & 41.03 & 48.72 & 49.88 & 49.30
    & 97.38
    & 21.52
    & 35.18 \\

    GPT-5.6-Luna~\citep{openai2026gpt56}
    & 42.46 & 49.73 & \textbf{51.83} & 50.78
    & 93.59
    & 22.84
    & 36.58 \\

    GPT-5.6-Terra~\citep{openai2026gpt56}
    & 40.32 & 45.36 & 47.04 & 46.20
    & 99.07
    & 20.15
    & 34.27 \\

    GPT-5.6-Sol~\citep{openai2026gpt56}
    & 43.05 & 49.45 & 49.59 & 49.52
    & 92.79
    & 23.10
    & 37.06 \\

    \midrule
    \rowcolor{openbg}
    \multicolumn{8}{c}{\textbf{\textit{Open-Source VLMs}}} \\
    \midrule

    Qwen3.8-27B~\citep{qwen38}
    & 53.43 & 33.68 & 34.26 & 33.97
    & 92.20
    & 19.62
    & 43.29 \\

    Qwen3.6-35B-A3B~\citep{qwen36_35b_a3b}
    & 48.96 & 16.09 & 15.62 & 15.85
    & 99.69
    & 8.84
    & 36.93 \\

    Gemma-4-31B-it~\citep{team2026gemma}
    & 44.28 & 24.32 & 27.82 & 26.07
    & 97.08
    & 11.44
    & 34.42 \\

    Qwen3.5-9B~\citep{qwen35blog}
    & 47.11 & 16.74 & 15.52 & 16.13
    & 90.68
    & 7.95
    & 35.36 \\

    Qwen3.5-4B~\citep{qwen35blog}
    & 41.21 & 9.96 & 9.92 & 9.94
    & 90.97
    & 4.78
    & 30.28 \\

    Qwen3-VL-8B-Instruct~\citep{yang2025qwen3}
    & 14.83 & 3.88 & 3.18 & 3.53
    & \textbf{100.00}
    & 1.49
    & 10.82 \\

    TimeLens-8B~\citep{zhang2026timelens}
    & 49.28 & -- & -- & --
    & 17.50
    & --
    & -- \\

    LLaVA-ST-Qwen2-7B~\citep{li2025llava}
    & 21.45 & 35.55 & 36.22 & 35.89
    & 0.00
    & 8.69
    & 17.62 \\

    \midrule

    \textbf{VRef-STG 8B}
    & 51.90 & \textbf{51.04} & \textbf{54.39} & \textbf{52.72}
    & \textbf{100.00}
    & \medalicon{silver}\,\silvertext{29.37}
    & 45.14 \\

    \textbf{VRef-STG 9B}
    & \textbf{54.87} & 48.53 & 54.18 & 51.35
    & 99.69
    & \medalicon{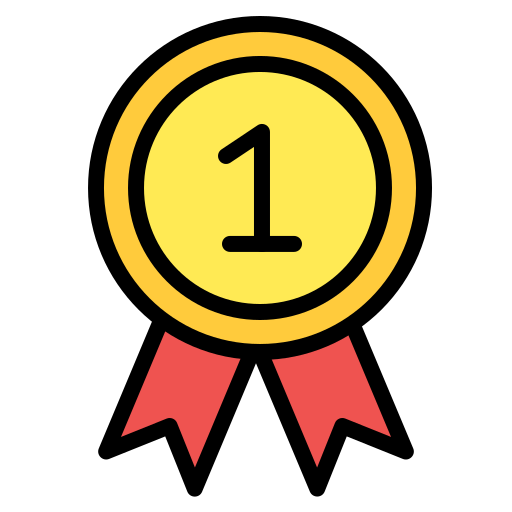}\,\goldtext{30.57}
    & \medalicon{gold}\,\goldtext{47.58} \\

    \bottomrule
    \end{tabularx}
\end{table}

\begin{table}[t]
    \captionsetup{skip=4pt}
    \caption{
    Benefit of VRef-STG-55K to text-query STG.
    We train each backbone on VidSTG alone and VidSTG + VRef-STG-55K, respectively. The models are evaluated on VidSTG test split.
    }
    \centering
    \input{tabs/vidstg_transfer}
    \label{tab:vidstg_transfer}
\end{table}

%% file: tabs/vidstg_transfer.tex
\begingroup
\small
\setlength{\tabcolsep}{2pt}
\renewcommand{\arraystretch}{1.12}
\begin{tabular*}{\linewidth}{@{\extracolsep{\fill}}lrrrr@{}}
\toprule
\textbf{Training data / schedule} & m$_{\mathrm{tIoU}}$ & m$_{\mathrm{vIoU}}$ & vIoU@0.3 & vIoU@0.5 \\
\midrule
\multicolumn{5}{c}{\textit{Qwen3-VL-8B}} \\
\midrule
VidSTG only & 51.91 & 23.47 & 34.25 & 19.39 \\
VidSTG + VRef-STG-55K & \textbf{52.07} & \textbf{23.53} & \textbf{34.64} & \textbf{19.43} \\
\midrule
\multicolumn{5}{c}{\textit{Qwen3.5-9B}} \\
\midrule
VidSTG only & 54.09 & 25.10 & 37.34 & 21.00 \\
VidSTG + VRef-STG-55K & \textbf{54.21} & \textbf{25.60} & \textbf{37.82} & \textbf{21.70} \\
\bottomrule
\end{tabular*}
\endgroup

%% file: sec/5_conclusion.tex
\section{Conclusion}
\label{conclusion}
In this work, we introduced VRef-STG, a task for localizing a target entity in space and time within a video using a reference image and a textual query. This formulation goes beyond text-only entity specification by requiring cross-source identity association between the reference image and the corresponding instance in the target video. To support this task, we constructed VRef-STG-55K for large-scale training and VRef-STG-Bench for systematic evaluation. On VRef-STG-Bench, our 9B and 8B models achieve the top two JGS results among all evaluated models, with VRef-STG-9B attaining the highest VRef Score. VRef-STG-9B further outperforms all reported open-source models on both temporal and spatial grounding in OmniCompass-VL, establishing a strong baseline for identity-specific, cross-source video grounding with visual references.

\noindent\textbf{Limitations}. Although our models perform strongly in cross-source identity association and joint STG, the current data and evaluation still have limitations. First, VRef-STG-55K can be scaled to better reflect the diversity of user-provided references. Second, VRef-STG-Bench provides only one reference image per sample, whereas a target may have multiple valid references under different visual conditions. We will expand the data and bench in future work, including finer-grained negatives where the same target performs a non-queried action in the same video.

%% file: sec/X_suppl.tex
\pdfbookmark[0]{Appendix}{vref-appendix}
\section*{Appendix}
The appendix provides additional details and analyses of VRef-STG.
\begin{itemize}
    \item \textbf{Appendix~\ref{appendix:detials_of_data}} presents dataset construction and statistics, complementing Sec.~\ref{sec:data} of the main paper.
    \item \textbf{Appendix~\ref{appendix:detials_of_evaluation}} details evaluation protocols, baseline adaptations, and prompts, expanding on Sec.~\ref{sec:exp_setup}.
    \item \textbf{Appendix~\ref{appendix:omnicompass}} reports extended OmniCompass-VL results and evaluation settings, supplementing Sec.~\ref{sec:results}.
    \item \textbf{Appendix~\ref{appendix:case_study}} provides additional qualitative results and a failure case related to the case study in Sec.~\ref{sec:results}.
    \item \textbf{Appendix~\ref{appendix:more_disscussion}} analyzes reference modalities and image sources and presents a qualitative comparison between visual and textual references, expanding on the visual-reference analyses in Sec.~\ref{sec:discussion}.
    \item \textbf{Appendix~\ref{appendix:extended_related_work}} places VRef-STG in the context of related multimodal research.
    \item The \textbf{demo video} illustrates the VRef-STG task motivation, training pipeline, and temporally gated reward design. It further presents five dynamic video demonstrations of VRef-STG-9B on VRef-STG-Bench, including positive grounding across appearance and shape variations, a visual-vs.-textual reference comparison, a failure case analysis, and negative-query rejection.

\end{itemize}

\FloatBarrier
\section{Dataset and Benchmark Details}
\label{appendix:detials_of_data}

\subsection{Construction of VRef-STG-55K}
\label{app:data_construction}

\begin{figure}[t]
  \centering
  \includegraphics[width=\textwidth]{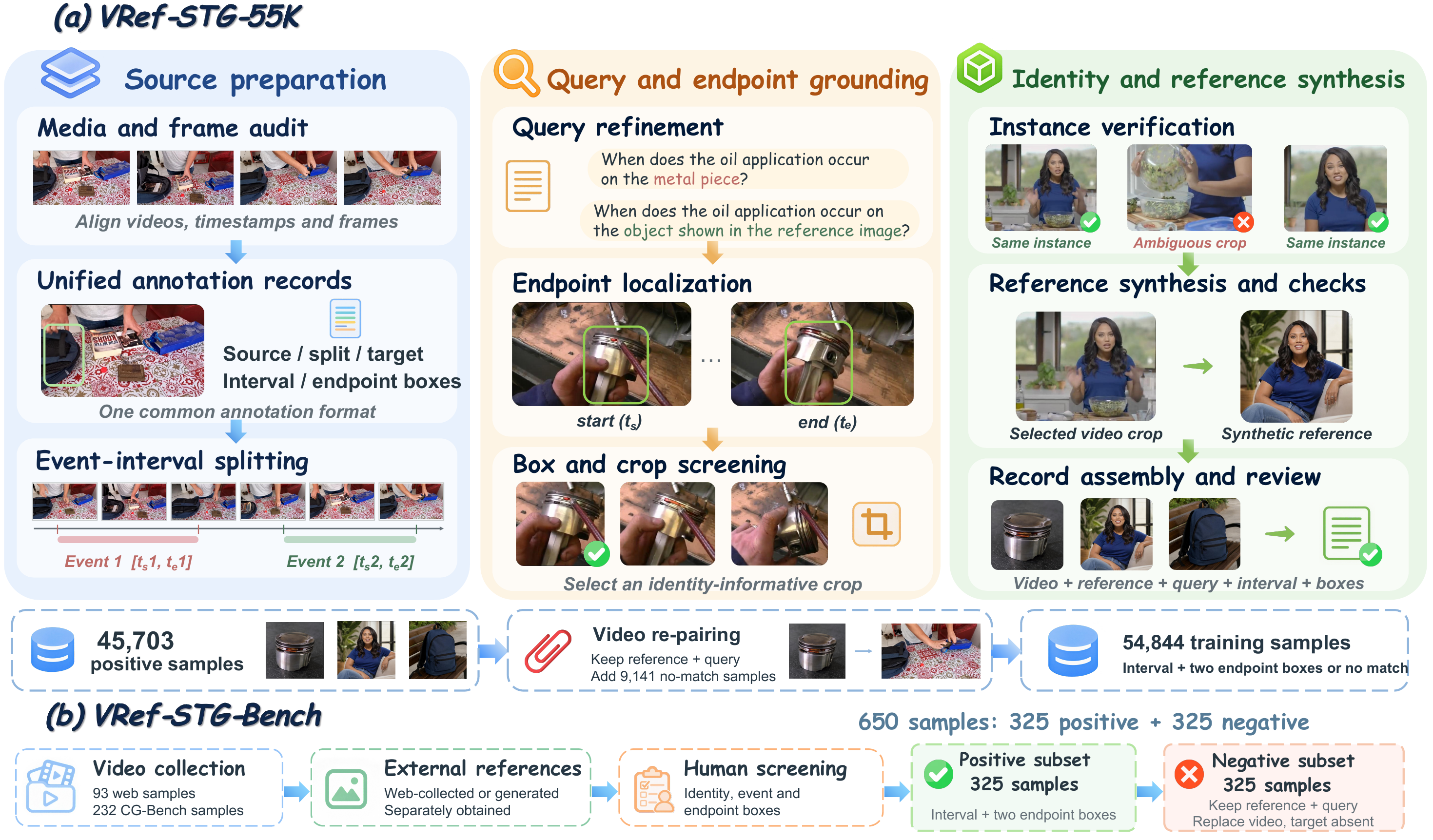}
    \caption{\textbf{Construction pipelines of VRef-STG-55K and VRef-STG-Bench.}
    \textbf{(a)} A nine-step pipeline converts multi-source video annotations into reference-conditioned training samples for VRef-STG-55K across three stages: \textit{source preparation} standardizes event-level records; \textit{query refinement and endpoint grounding} extracts identity-agnostic event queries, boundary boxes, and candidate target crops; and \textit{identity verification and reference synthesis} generates verified, pixel-disjoint reference images. Subsequent video re-pairing augments the 45,703 positive samples with 9,141 no-match negatives, yielding 54,844 training samples in total.
    \textbf{(b)} VRef-STG-Bench pairs 325 human-screened positive samples (93 from web videos and 232 from CG-Bench, each with an independently collected or synthesized reference image) with 325 negative counterparts that retain the same input but substitute a video where the target entity is absent.}
  \label{fig:supp_data_pipeline}
\end{figure}

To build VRef-STG-55K, we curate and convert annotations from six existing temporal grounding, tracking, and video QA datasets, including TimeLens-100K \citep{zhang2026timelens}, TimeLens2-93K \citep{zhu2026timelens2}, VideoChat-R1 \citep{li2025videochatr1}, VideoChat3-LV116K \citep{videochat3}, PinPointing \citep{seo2025pinpointing}, and the VideoTrack subset of Molmo2 \citep{clark2026molmo2}, into a unified reference-conditioned format.
As shown in Fig.~\ref{fig:supp_data_pipeline}(a), the curation pipeline consists of nine steps organized into three stages, followed by negative augmentation.

\vspace{+1mm}
\noindent\textbf{Source preparation (steps 1--3).}
We first standardize the raw videos and their source annotations.
\textit{(1) Media and frame audit.}
To begin with, we inspect the source media and align annotated timestamps and frames with the corresponding videos, establishing a consistent frame-level timeline for subsequent localization.
\textit{(2) Unified annotation records.}
After aligning the media, we convert heterogeneous source annotations into a unified schema while retaining their dataset origin, split, target identity, temporal interval, and spatial boxes.
\textit{(3) Event-interval splitting.}
Based on these unified records, we further split multi-event trajectories into event-specific instances, associating each target occurrence with its own temporal boundaries so that a single video can yield multiple distinct training examples.

\vspace{+1mm}
\noindent
\textbf{Query refinement and endpoint grounding (steps 4--6).}
With the event intervals isolated, we refine the textual queries and extract spatial annotations at the interval boundaries.
\textit{(4) Query refinement.}
First, we filter and rewrite source queries to strip out category names and appearance descriptions that identify the target, while preserving constraints that define the event.
For example, ``the teal backpack is moved'' is rewritten as ``the referenced object is moved,'' shifting target identification to the reference image while keeping event semantics in the query.
\textit{(5) Endpoint localization.}
In parallel, we extract target bounding boxes at the annotated start and end frames from tracking trajectories, segmentation masks, or temporal interpolation.
For datasets lacking spatial boxes, we apply the LocateAnything model \citep{wang2026locateanything} to generate box proposals; for point-supervised sources, we additionally require the proposal to enclose the annotated point.
\textit{(6) Box and crop screening.}
Once the endpoint boxes are obtained, we verify target visibility at both boundaries and select a clear, identity-informative crop from up to five candidate frames sampled across the video, applying padding and size filtering to prepare the crop for reference synthesis.

\vspace{+1mm}
\noindent
\textbf{Identity verification and reference synthesis (steps 7--9).}
Building on the localized endpoints and candidate crops, we then generate pixel-disjoint visual references and verify cross-view identity consistency.
\textit{(7) Instance verification.}
Prior to image generation, we prompt Qwen3.6-35B-A3B  \citep{qwen36_35b_a3b} to jointly inspect the endpoint frames, enlarged target crops, and the selected candidate crop, retaining only records where both endpoints and the crop depict the exact same instance without ambiguous distractors.
\textit{(8) Reference synthesis and checks.}
Conditioned on the verified crop, we use GPT-Image-2  \citep{openai2026gptimage2} to synthesize an external reference image that preserves the target's defining identity cues while varying its background, pose, or viewpoint.
This identity constraint also arises in subject personalization~\citep{cui2024idadapter}, instruction-guided editing~\citep{lin2025pixwizard}, multi-image composition~\citep{wei2026mico}, and multi-reference editing~\citep{wei2026uniref}.
We subsequently validate the synthesized image with the same VLM~\citep{qwen36_35b_a3b} to ensure identity preservation and sufficient visual variation, complemented by perceptual hashing to filter out near-duplicates of the source crop.
\textit{(9) Record assembly and review.}
Finally, we assemble the video, synthesized reference, refined query, temporal interval, and endpoint boxes into a positive sample and run a final consistency check with Qwen3.6-35B-A3B~\citep{qwen36_35b_a3b}, yielding 45,703 positive samples across 29,880 unique videos.

\vspace{+1mm}
\noindent
\textbf{Negative augmentation.}
Beyond positive examples, we take validated reference--query pairs and re-pair them with non-matching videos in which the referenced entity is absent.
This step yields 9,141 negative examples (20\% of the positive set), bringing VRef-STG-55K to 54,844 training examples in total.

\subsection{Construction of VRef-STG-Bench}
\label{app:benchmark_construction}

\textbf{Video collection, reference pairing, and human screening.}
Fig.~\ref{fig:supp_data_pipeline}(b) outlines the curation pipeline of VRef-STG-Bench, which consists of 325 positive and 325 paired negative examples.
To construct the positive subset, we curate 93 web videos and 232 long videos from CG-Bench.
Each target instance is paired with a pixel-disjoint reference image that is either independently collected (45 examples, 13.85\%) or synthesized (280 examples, 86.15\%) to depict the same identity under different visual conditions (\eg, altered background, pose, or lighting).
For annotation and quality control, human annotators directly label temporal intervals and endpoint bounding boxes for all 93 web videos, while conducting manual quality filtering on the 232 CG-Bench samples to verify unambiguous identity correspondence, identity-free event queries, and accurate spatio-temporal annotations.
Across the 325 positive examples, the videos have a mean duration of 145.10\,s (median 135.30\,s), whereas ground-truth event intervals average 7.29\,s (median 5.00\,s).

\vspace{+1mm}
\noindent
\textbf{Negative subset construction.}
Building on the verified positive set, we construct a paired negative counterpart for each positive example by retaining its reference image and event query while replacing the video with one in which the referenced entity never appears.
This pairing yields 325 negative examples that require an explicit no-match prediction.
Combined with the 325 positive examples, the resulting 650-sample benchmark jointly evaluates spatio-temporal localization accuracy and false-match rejection.

\subsection{Statistics of VRef-STG-55K}
\label{app:data_statistics}

We then analyze the statistical distributions of VRef-STG-55K across data sources, semantic categories, visual attributes, and spatio-temporal granularity.

\begin{figure}[b]
  \centering
  \includegraphics[width=\textwidth]{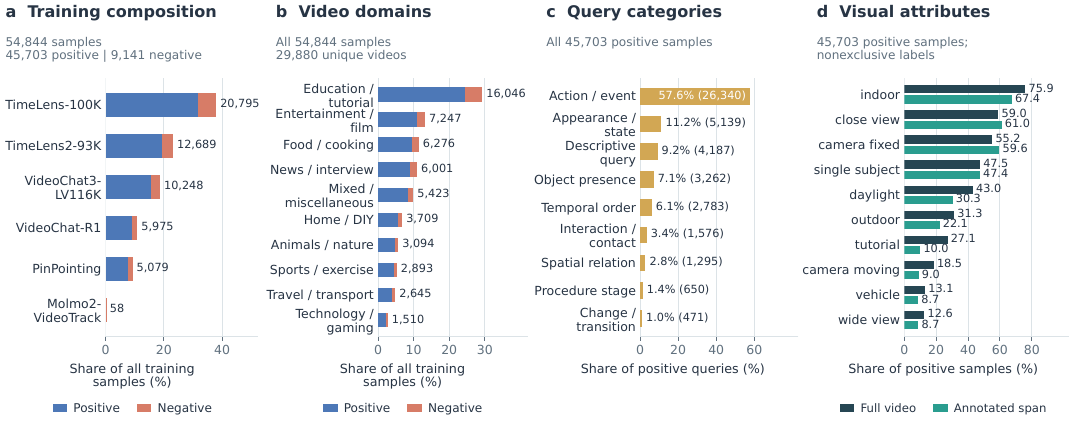}
  \caption{\textbf{Dataset composition, query categories, and visual attributes of VRef-STG-55K.}
  \textbf{(a, b)} Source-corpus and video-domain distributions across all 54,844 training examples (29,880 unique videos).
  \textbf{(c)} Distribution of query categories over the 45,703 positive examples, as negative examples reuse queries from their positive counterparts.
  \textbf{(d)} Comparison of non-exclusive visual attributes between full videos and annotated event spans.}
  \label{fig:supp_data_composition}
\end{figure}

\vspace{+1mm}
\noindent
\textbf{Source composition, video domains, and query categories.}
As shown in Fig.~\ref{fig:supp_data_composition}(a), VRef-STG-55K comprises 54,844 training examples (45,703 positive and 9,141 negative) drawn from six sources, with TimeLens-100K (20,795) \citep{zhang2026timelens}, TimeLens2-93K (12,689) \citep{zhu2026timelens2}, and VideoChat3-LV116K (10,248) \citep{videochat3} contributing the largest shares.
Across all 54,844 training examples (spanning 29,880 unique videos), the most common video domains are education and tutorials (29.3\%), entertainment and film (13.2\%), food and cooking (11.4\%), and news and interviews (10.9\%) (Fig.~\ref{fig:supp_data_composition}(b)).
Because static identity-identifying appearance terms are stripped during query refinement, positive queries primarily specify actions and events (57.6\%), followed by event-related appearance or state queries (11.2\%) and descriptive queries (9.2\%), with the remainder spanning object presence, temporal order, interaction or contact, spatial relations, procedure stages, and change or transition (Fig.~\ref{fig:supp_data_composition}(c)).

\vspace{+1mm}
\noindent
\textbf{Full-video vs.\ event-span visual attributes.}
To examine how local target events relate to their broader video context, Fig.~\ref{fig:supp_data_composition}(d) compares non-exclusive visual attributes assigned at the full-video level against those within the annotated event spans.
Indoor environments (75.9\% of full videos vs.\ 67.4\% of event spans), close-up views (59.0\% vs.\ 61.0\%), fixed-camera shots (55.2\% vs.\ 59.6\%), and single-subject scenes (47.5\% vs.\ 47.4\%) are common at both levels.
In contrast, multi-step instructional contexts such as tutorials (27.1\% vs.\ 10.0\%) and camera movement (18.5\% vs.\ 9.0\%) occur much more often across full videos than within individual target intervals, indicating that target events typically occupy stable, localized segments within complex recordings.

\begin{figure}[t]
  \centering
  \includegraphics[width=\textwidth]{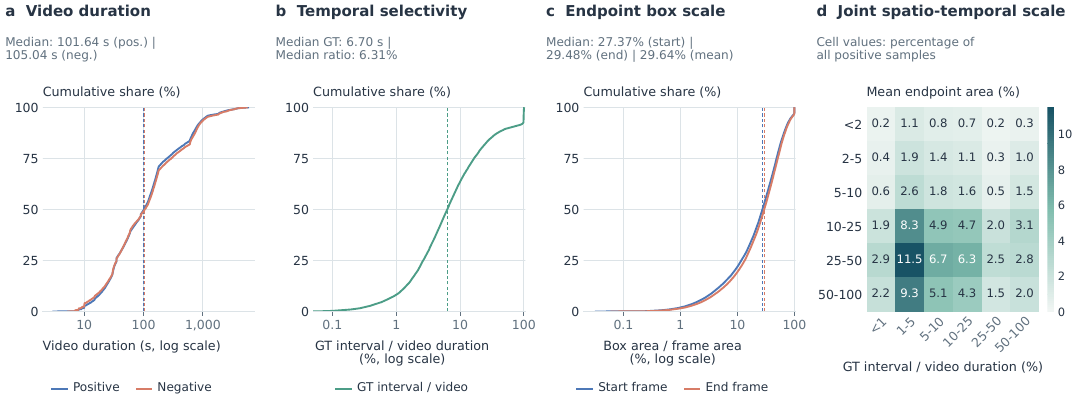}
  \caption{\textbf{Spatio-temporal granularity of VRef-STG-55K.}
  \textbf{(a)} Query-weighted cumulative distributions of full-video duration for positive and negative examples, with dashed lines marking their medians.
  \textbf{(b)} Cumulative distribution of temporal selectivity ($s_{\tau}$), defined as the ratio of ground-truth interval duration to full-video duration.
  \textbf{(c)} Cumulative distributions of target bounding-box area at the start and end frames, normalized by full-frame area.
  \textbf{(d)} Joint distribution of mean endpoint box area ($\bar{a}$) and temporal selectivity ($s_{\tau}$) across positive examples.}
  \label{fig:supp_data_temporal}
\end{figure}

\vspace{+1mm}
\noindent
\textbf{Temporal coverage and selectivity.}
Figure~\ref{fig:supp_data_temporal}(a) plots the cumulative distributions of full-video duration, which have medians of 101.64\,s for positive samples and 105.04\,s for negative samples.
By comparison, ground-truth event intervals are brief, with a median duration of 6.70\,s and 55.8\% of intervals lasting between 2 and 10\,s.
To measure what proportion of the full video each event occupies, we define temporal selectivity $s_{\tau}$ as the percentage of the full-video duration $D$ covered by the ground-truth interval $[t_{s}, t_{e}]$:
\begin{equation}
  s_{\tau}=100\frac{t_e-t_s}{D}.
\end{equation}
Across positive samples, the median and 90th percentile of $s_{\tau}$ are 6.31\% and 60.02\% (Fig.~\ref{fig:supp_data_temporal}(b)), requiring models to pinpoint short occurrences within long videos.

\vspace{+1mm}
\noindent
\textbf{Spatial scale and joint distribution.}
Similarly, we measure the spatial scale of ground-truth targets by expressing each bounding box $b=(x_{\min},y_{\min},x_{\max},y_{\max})$ (normalized to $[0,1000]$) as a percentage of the full-frame area:
\begin{equation}
  a(b)=100\frac{(x_{\max}-x_{\min})(y_{\max}-y_{\min})}{1000^2}.
\end{equation}
As shown in Fig.~\ref{fig:supp_data_temporal}(c), the median target box areas at the start and end boundaries are 27.37\% and 29.48\%, respectively; the per-example mean endpoint area $\bar{a}$ has a median of 29.64\%, with 17.9\% of positive samples occupying less than 10\% of the frame.
Finally, the joint distribution of $\bar{a}$ and $s_{\tau}$ (Fig.~\ref{fig:supp_data_temporal}(d)) shows that the largest single bin (11.5\% of positive examples) consists of targets occupying 25--50\% of the frame area on average while spanning only 1--5\% of the full video duration, highlighting the need for fine-grained spatio-temporal localization.

\FloatBarrier
\section{Details of Evaluation}
\label{appendix:detials_of_evaluation}

\subsection{Scoring and Denominators}
Evaluation is conducted separately on the positive and negative subsets of VRef-STG-Bench, each comprising 325 examples.
Specifically, TG, endpoint-box IoU, JGS, and VRef Score are evaluated on the positive subset, whereas Neg Acc is measured on the negative subset.
When processing long multimodal contexts, models often exhibit degraded instruction-following capabilities and occasionally fail to adhere to the required output format.
Evaluating across all examples directly (\ie, scoring unparseable outputs as zero) would heavily penalize models that fail only in output formatting, severely underestimating their actual VRef-STG performance.
To ensure a fair comparison, we define the \textit{valid sample count} as the number of model responses that can be successfully parsed according to the target evaluation format.
All metrics reported in Tab.~\ref{tab:main_res} of the main text are computed using this valid sample count within the corresponding subset as the denominator.
Detailed input frame settings for each model are provided in the following Appendix~\ref{appendix:video_input_setting}, and Tab.~\ref{tab:conditional_diagnostics} reports the exact valid sample counts alongside the corresponding scores for each model.

\begin{table}[t]
    \centering
    \captionsetup{skip=4pt}
    \caption{\textbf{Valid response statistics and conditional evaluation results on VRef-STG-Bench.} We report the valid sample counts (successfully parsed outputs out of 325 examples) on both the positive and negative subsets, along with the corresponding scores computed over these valid samples for each model.}
    \input{tabs/conditional_diagnostics}
    \label{tab:conditional_diagnostics}
\end{table}

\subsection{Video-Input Settings for Evaluation}
\label{appendix:video_input_setting}
Tab.~\ref{tab:main_frame_settings} summarizes the video frame sampling configurations used across all evaluated models.
For a fair comparison, we input as many video frames as possible in each model within its API limit or context budget, so that evaluation reflects grounding capability rather than insufficient frame sampling.
Specifically, sampled frames span the entire video timeline, and the visual reference image is provided in addition to these video frames (accounting for the $+1$ image budget in API-constrained models).
As for LLaVA-ST, which is a dedicated text-conditioned STVG model whose input interface accepts only a single video and a text query rather than interleaved image-and-video inputs, we convert the visual reference into a textual description and evaluate it under a two-stage reference-caption protocol (see Appendix~\ref{appendix:prompt_and_adaptations} for full details).
For our VRef-STG-8B and VRef-STG-9B, videos are sampled at 2~FPS, with the total frame count bounded between a minimum of 4 and a maximum of 448 frames.

\begin{table}[b]
    \centering
    \captionsetup{skip=4pt}
    \caption{\textbf{Video-input configurations for all models evaluated in Tab.~\ref{tab:main_res}.} To ensure a fair comparison, we maximize the number of input frames for each model within its API or context budget. The visual reference image is supplied in addition to the frame counts listed below (except for LLaVA-ST).}
    \label{tab:main_frame_settings}
    \begingroup
    \small
    \setlength{\tabcolsep}{4pt}
    \renewcommand{\arraystretch}{1.15}
    \begin{tabularx}{\linewidth}{@{}l l >{\raggedright\arraybackslash}X@{}}
    \toprule
    \textbf{Models} & \textbf{Video sampling} & \textbf{Note} \\
    \midrule
    GPT-5.5 / GPT-5.6 variants & 49 uniform frames & The API supports a maximum of 50 images. \\
    Gemini-3.1-Pro / Gemini-3.8-Flash & 256 uniform frames & Under the API maximum budget. \\
    Qwen3.8-Max / Qwen3.8-Flash & 249 uniform frames & The API supports a maximum of 250 images. \\
    Qwen3-VL-8B / Qwen3.8-27B & 2 FPS; 4--448 frames & -- \\
    Qwen3.5-4B / Qwen3.5-9B & 2 FPS; 4--448 frames &  -- \\
    Qwen3.6-35B-A3B & 2 FPS; 4--448 frames &  -- \\
    Gemma-4-31B-it & 2 FPS; 4--128 frames &  -- \\
    TimeLens-8B & 2 FPS; 4--448 frames &  -- \\
    LLaVA-ST-Qwen2-7B & 100 uniform frames & Reference caption followed by text-conditioned STVG. \\
    VRef-STG-8B / VRef-STG-9B & 2 FPS; 4--448 frames & Original queries; native endpoint JSON or no match. \\
    \bottomrule
    \end{tabularx}
    \endgroup
\end{table}

\input{sec/appendix_evaluation_prompts}

\section{OmniCompass Results and Protocol}
\label{appendix:omnicompass}

To further examine the generalization ability of our model beyond VRef-STG-Bench, we evaluate VRef-STG-9B on the external OmniCompass-VL benchmark~\citep{liu2026omnicompass}.

\begin{figure}[b]
    \centering
    \includegraphics[width=0.95\textwidth]{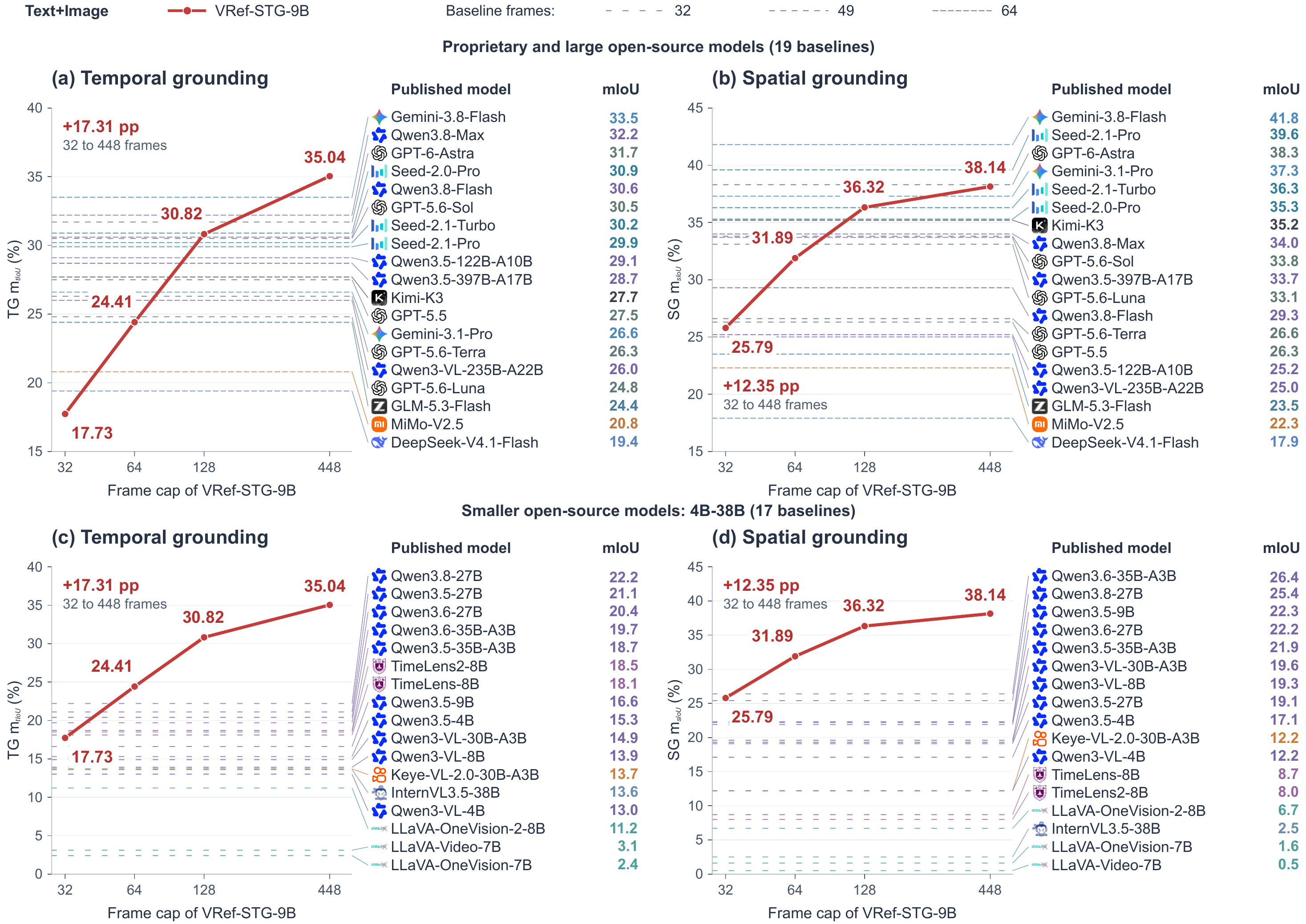}
    \caption{\textbf{Evaluation results on OmniCompass-VL (Text+Image).}
    (a) and (b) show the 19 proprietary and large open-source models evaluated with 49 or 64 frames; and (c) and (d) show the 17 smaller open-source models evaluated with 32 frames.
    The video-frame counts of the baselines are shown in the legend at the top of the figure.
    Red curves show the measured frame caps (32, 64, 128, and 448) of VRef-STG-9B in each corresponding task panel.}
    \label{fig:omnicompass_all_models}
\end{figure}

\vspace{+1mm}
\noindent
\textbf{Evaluation protocol.}
The primary comparison on OmniCompass-VL focuses on the Text+Image temporal grounding (TG) and spatial grounding (SG) tasks, each comprising 820 examples.
Following the official evaluation setting, the SG task supplies the ground-truth temporal interval in the prompt and asks the model to predict the corresponding endpoint bounding boxes; it is therefore evaluated independently of the model's TG predictions.
We evaluate VRef-STG-9B under frame caps of 32, 64, 128, and 448 (matching the upper bound used during training), and report the comparison against 36 baseline models in Fig.~\ref{fig:omnicompass_all_models}.

\vspace{+1mm}
\noindent
\textbf{Main Text+Image results.}
With a 64-frame cap, VRef-STG-9B already exceeds every baseline in the smaller open-source group on both TG and SG tasks.
At 128 frames, it reaches 30.82\% TG mIoU and 36.32\% SG mIoU, outperforming substantially larger open-source models—including Qwen3.5-397B-A17B and Qwen3-VL-235B-A22B—on both tasks.
Performance improves consistently as the frame cap increases: raising the cap from 64 to 448 frames yields gains of 10.63 percentage points in TG mIoU and 6.25 points in SG mIoU.
At 448 frames, VRef-STG-9B achieves the highest TG mIoU among all compared models at 35.04\%, surpassing the strongest baseline, Gemini-3.8-Flash, by 1.54 points.
Its SG mIoU reaches 38.14\%, closely matching GPT-6-Astra (38.3\%) and surpassing Gemini-3.1-Pro (37.3\%).

\begin{figure}[t]
    \centering
    \includegraphics[width=\linewidth]{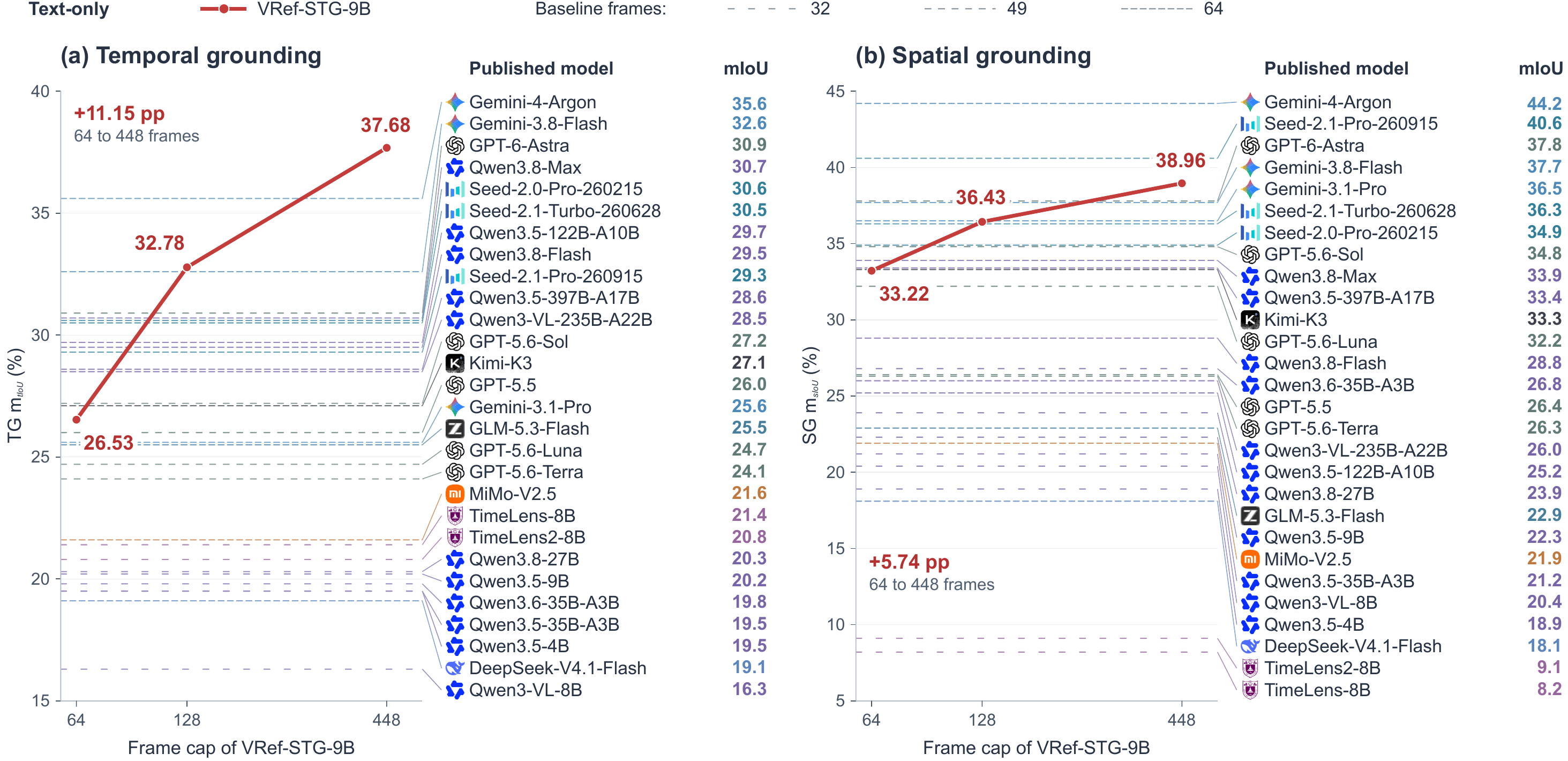}
    \captionsetup{skip=4pt}
    \caption{\textbf{Text-only grounding and frame scaling on OmniCompass-VL.}
    Red curves show VRef-STG-9B with frame caps of 64, 128, and 448 for (a) temporal grounding and (b) spatial grounding.
    The video-frame counts of the baselines are shown in the legend at the top of the figure.}
    \label{fig:omnicompass_text_scaling}
\end{figure}

\vspace{+1mm}
\noindent
\textbf{Additional grounding settings.}
Beyond the Text+Image setting used in training, we also evaluate VRef-STG-9B with text-only queries on OmniCompass-VL.
As shown in Fig.~\ref{fig:omnicompass_text_scaling}, under the same 64-frame budget, our model outperforms most open-source baselines on SG and surpasses several proprietary baselines on individual grounding metrics.
At the maximum input cap of 448 frames, it achieves a TG mIoU of 37.68\%, exceeding the TG scores of most proprietary models.
These results further demonstrate that VRef-STG-9B generalizes well from the Text+Image training setting to text-only STG.

\section{More Case Studies}
\label{appendix:case_study}

\begin{figure}[t]
    \centering
    \includegraphics[width=0.94\textwidth]{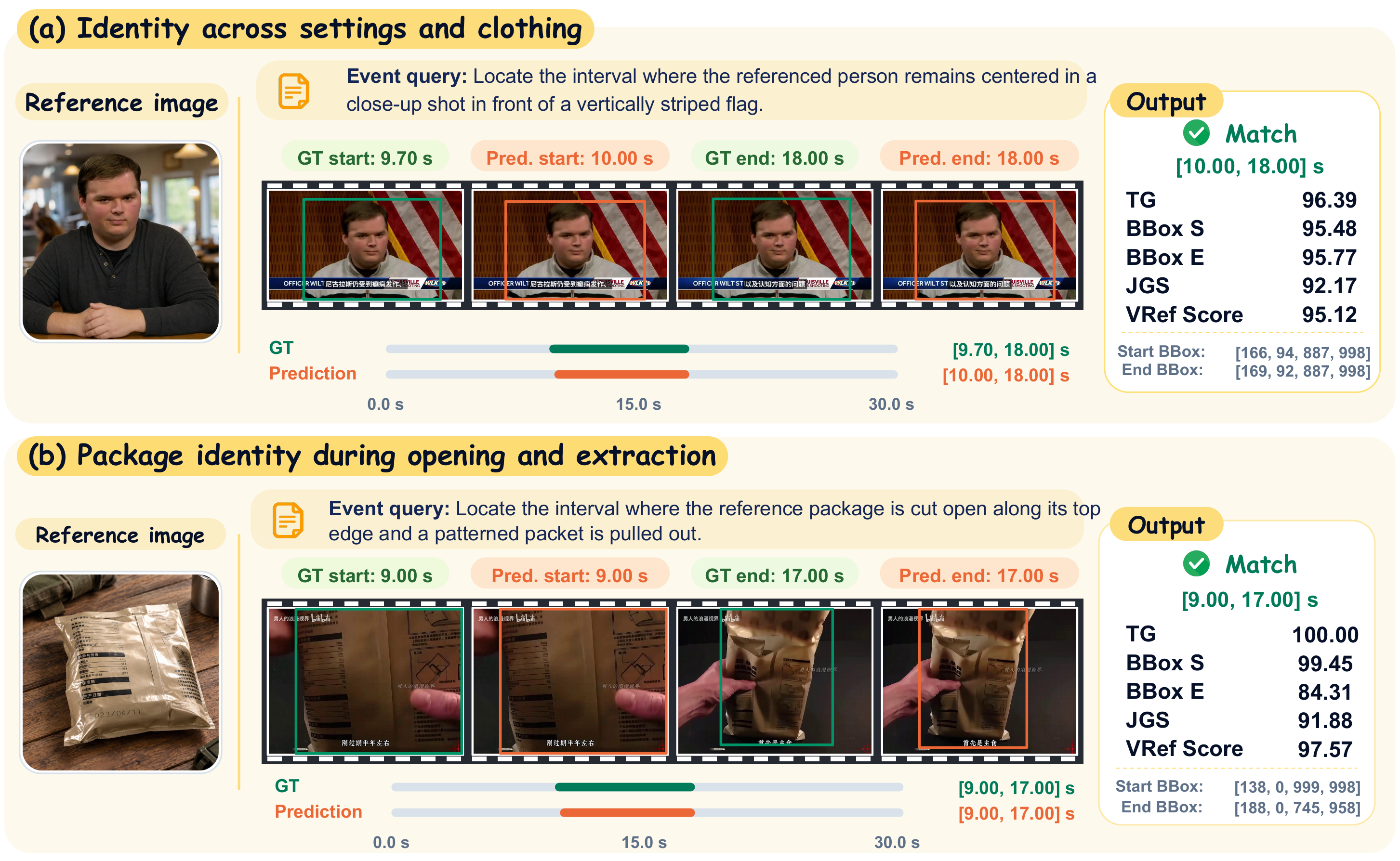}
    \caption{
    \textbf{Qualitative results of VRef-STG-9B on two successful cases from VRef-STG-Bench.}
    (a) In the first case, VRef-STG-9B identifies the referenced person in a close-up shot in front of a vertically striped flag, despite changes in clothing and setting between the reference image and the video.
    The predicted interval closely matches the ground-truth annotation, and both endpoint boxes accurately localize the target.
    (b) In the second case, the model localizes the event in which the referenced package is cut open and a patterned packet is extracted.
    VRef-STG-9B predicts the annotated temporal interval accurately and localizes the package at both endpoints despite object deformation and partial hand occlusion.
    Green and orange boxes indicate ground truth and predictions, respectively.
    }
    \label{fig:additional_success_cases}
\end{figure}

In Fig.~\ref{fig:additional_success_cases}, we present two additional qualitative examples from VRef-STG-Bench.
The first case requires the model to locate the referenced person in a close-up shot in front of a vertically striped flag.
Although the reference image depicts the person in a different setting and outfit, VRef-STG-9B correctly retrieves the target occurrence and predicts $[10.00, 18.00]$\,s, closely matching the ground-truth interval of $[9.70, 18.00]$\,s.
The predicted start and end boxes achieve IoUs of 95.48\% and 95.77\%, respectively, demonstrating accurate spatial localization at both temporal boundaries.

The second case involves opening the referenced package along its top edge and extracting a patterned packet.
Compared with the intact package shown in the reference image, the package in the video undergoes noticeable shape deformation and is partially occluded by the person's hands.
VRef-STG-9B predicts the exact annotated interval, $[9.00, 17.00]$\,s, while its endpoint boxes remain tightly aligned with the referenced package, achieving IoUs of 99.45 and 84.31.
Together, these examples show that our model reliably associates the visual reference with the queried event despite substantial variations in scene, clothing, object shape, and visibility.

\begin{figure}[t]
    \centering
    \includegraphics[width=0.92\textwidth]{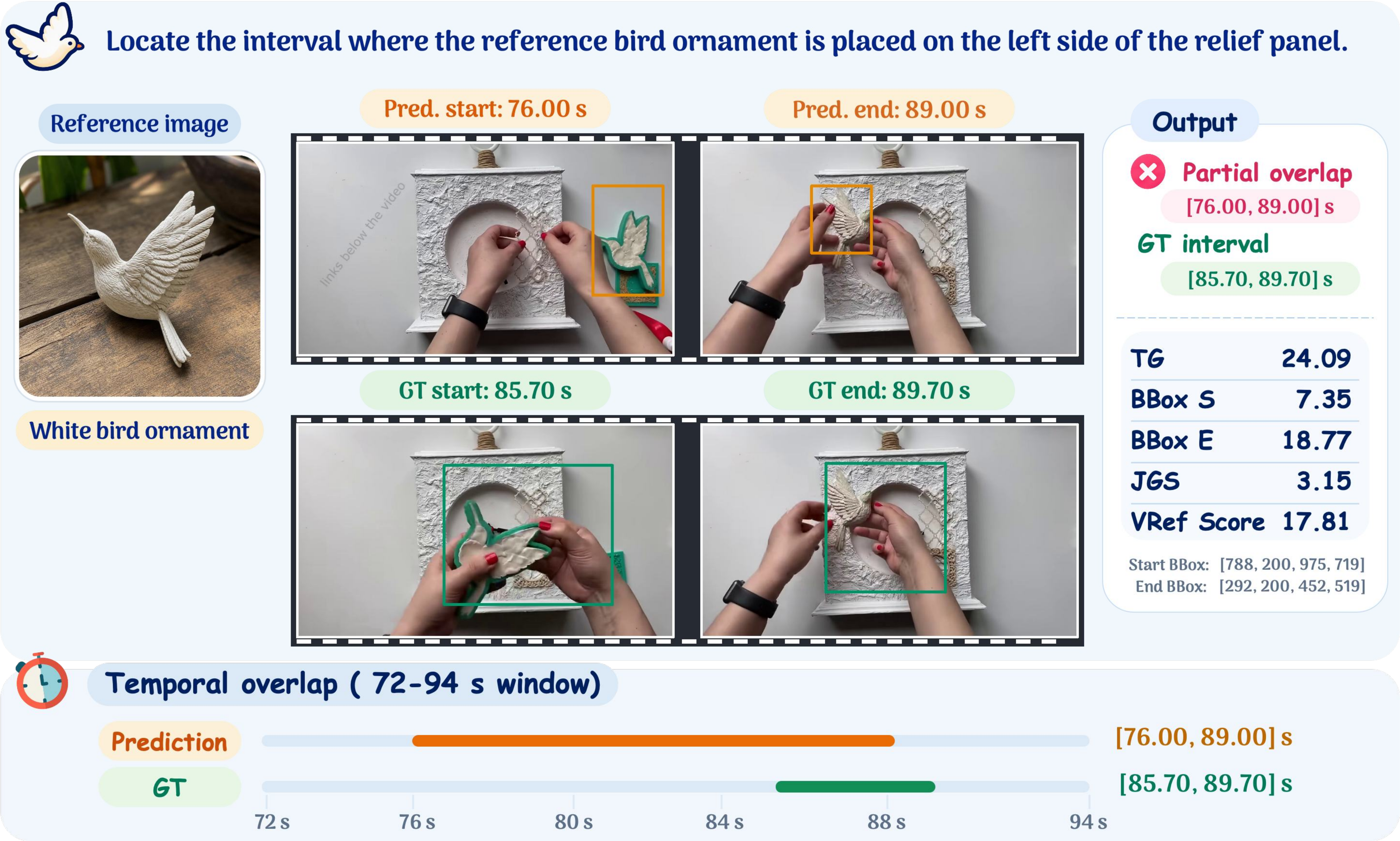}
    \caption{
    \textbf{A failure case of VRef-STG-9B involving a visually related object and a neighboring operation.}
    The query asks when the referenced white bird ornament is placed on the left side of a relief panel.
    The model predicts $[76.00, 89.00]$\,s, whereas the annotated interval is $[85.70, 89.70]$\,s.
    The start box mistakenly selects a green bird-shaped mold during a preceding operation, while the end box correctly encloses the white ornament within the annotated event.
    The resulting temporal IoU is 24.09\% and the VRef Score is 17.81\%.
    Orange and green boxes indicate predictions and ground-truth annotations, respectively.
    }
    \label{fig:failure_case}
\end{figure}

\vspace{+1mm}
\noindent
\textbf{Failure case.}
Fig.~\ref{fig:failure_case} illustrates a failure case where VRef-STG-9B misassociates the reference entity during an adjacent operation.
The reference image depicts a white bird ornament, and the query specifies its placement on the left side of a relief panel; however, the video also contains a visually similar green bird-shaped mold on the right alongside several nearby crafting steps.
VRef-STG-9B predicts $[76.00, 89.00]$\,s, starting prematurely during the preceding green-mold operation and ending within the ground-truth interval $[85.70, 89.70]$\,s.
Consequently, the start box mistakenly selects the green mold, whereas the end box correctly encloses the white ornament.
Because the prediction combines partial temporal overlap with an incorrect target at the start frame, it yields a temporal IoU of 24.09, a JGS of 3.15, and a VRef Score of 17.81.
This case highlights the challenge of distinguishing both the exact target instance and its specific role in an event when visually related objects co-occur in the same scene.

\FloatBarrier
\section{The Value of Visual References}
\label{appendix:more_disscussion}

Our formulation of VRef-STG uses visual references to specify target entities for spatio-temporal grounding.
In this section, we examine the impact of reference modality (Appendix~\ref{appendix:reference_modality}) and reference image source (Appendix~\ref{appendix:reference_source}), followed by a qualitative comparison between visual and textual references (Appendix~\ref{appendix:role_visual_ref}).

\subsection{Reference Modality}
\label{appendix:reference_modality}
To examine the role of visual references, we replace the reference image of each positive example in VRef-STG-Bench with a detailed caption while keeping the video, event query, and grounding annotations unchanged.
As shown in Tab.~\ref{tab:reference_design}, substituting reference images with text descriptions consistently degrades performance across both the image-conditioned SFT baseline and our final VRef-STG models.
To decouple this drop from training--evaluation modality mismatch, we additionally train a caption-conditioned Qwen3-VL-8B counterpart via SFT on VRef-STG-55K with all reference images replaced by detailed captions.
Although this caption-trained counterpart partially narrows the gap (raising the VRef Score from 36.50 to 37.37), it still lags substantially behind the image-conditioned SFT baseline evaluated with visual references (43.44).
These results confirm that visual references provide more reliable instance specification than textual descriptions for our task.

\begin{table}[t]
    \captionsetup{skip=4pt}
    \caption{
    \textbf{Ablation on reference modality on the positive subset of VRef-STG-Bench.}
    \textit{Image} denotes using the original reference image. \textit{Caption} denotes a detailed textual description with the video, query, and annotations unchanged.
    }
    \centering
    \input{tabs/reference_design}
    \label{tab:reference_design}
\end{table}

\subsection{Reference Image Sources}
\label{appendix:reference_source}
To further investigate how the source of reference images affects VRef-STG, we compare independent external reference images against target crops extracted directly from the ground-truth video.
Based on VRef-STG-55K and VRef-STG-Bench, we construct three aligned training and evaluation variants: \textit{Original} retains the external reference images, whereas \textit{Start crop} and \textit{End crop} replace them with crops of the ground-truth target boxes from the start and end frames of the annotated event, respectively.
For both Qwen3-VL-8B and Qwen3.5-9B, we train a separate SFT model on each training variant and evaluate it on the positive subset of VRef-STG-Bench across all three evaluation reference types.

\begin{figure}[t]
    \centering
    \includegraphics[width=\textwidth]{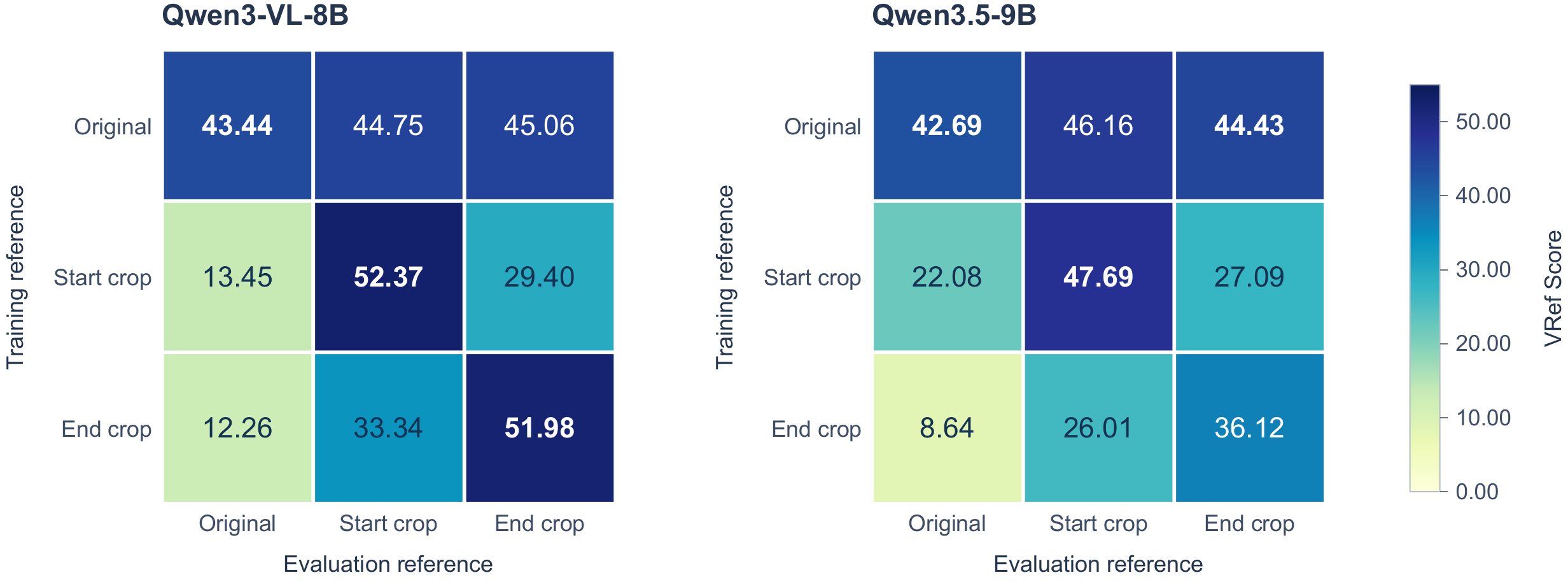}
    \caption{
    \textbf{Ablation on reference-image sources.}
    Rows and columns indicate training and evaluation reference types, respectively.
    Cells report VRef Score; bold marks the best result in each column for each backbone.
    }
    \label{fig:reference_source_heatmap}
\end{figure}

As shown in Fig.~\ref{fig:reference_source_heatmap}, matching the training and evaluation reference types yields the highest score in most evaluation conditions (five out of six columns across the two backbones).
However, models trained on in-video crops suffer severe performance drops when evaluated with external references (\textit{Original}).
Specifically, under \textit{Original} evaluation, Qwen3-VL-8B drops from a VRef Score of 43.44 (\textit{Original} training) to 13.45 (\textit{Start crop}) and 12.26 (\textit{End crop}); similarly, Qwen3.5-9B drops from 42.69 to 22.08 and 8.64, respectively.
In contrast, models trained with external references generalize robustly across all three evaluation settings, and  the model trained on Qwen3.5-9B even outperforms \textit{End crop} training when evaluated on \textit{End crop} references (44.43 vs.\ 36.12).
These results indicate that training solely on crops from the target video induces shortcut matching and limits generalization to cross-view external references, underscoring the necessity of external-reference curation in VRef-STG-55K.

\subsection{Role of Visual References}
\label{appendix:role_visual_ref}
\begin{figure}[t]
    \centering
    \includegraphics[width=\textwidth]{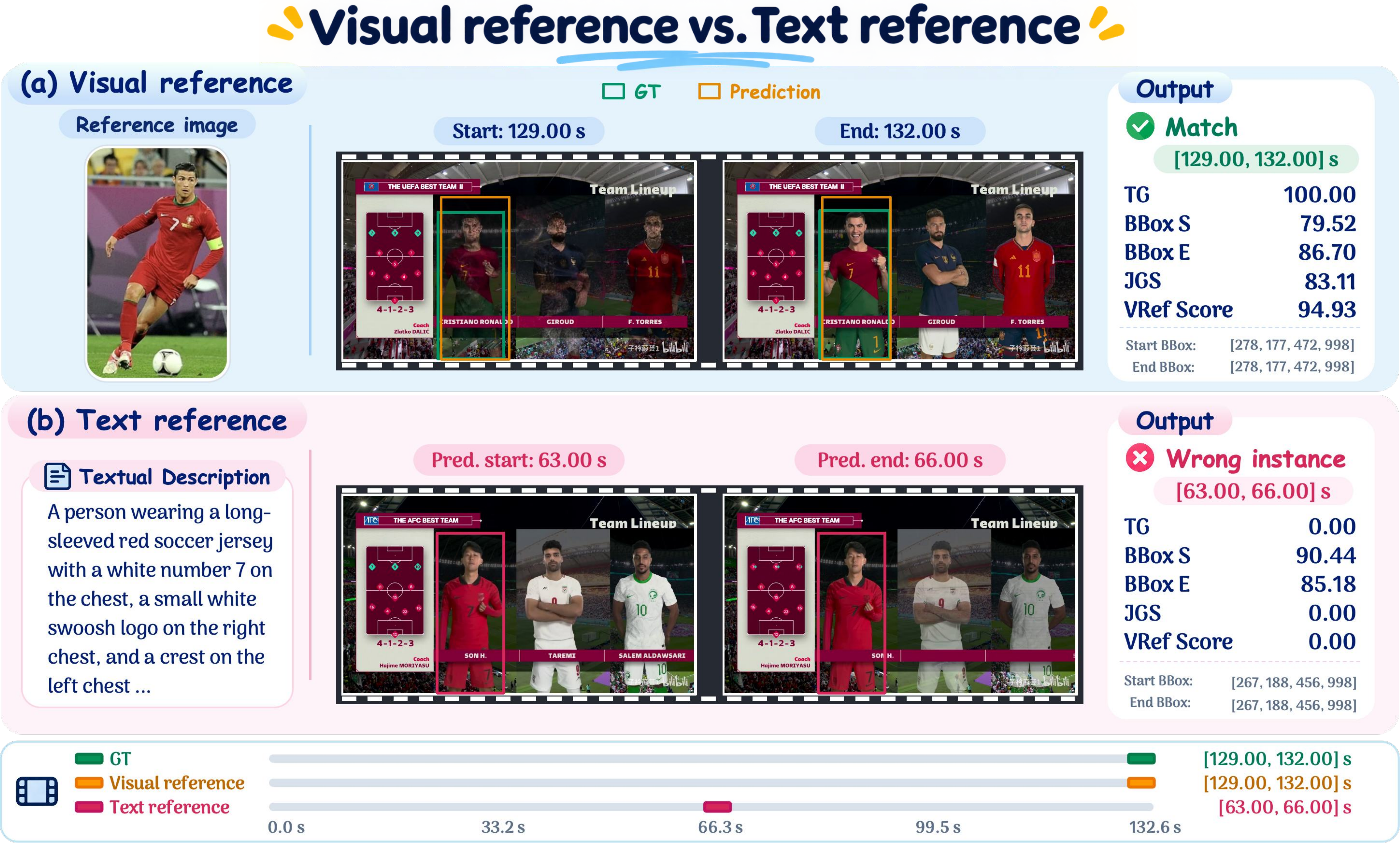}
   \caption{
    \textbf{Qualitative comparison of image and caption references using the same VRef-STG-9B model.}
    The video features multiple players wearing red kits.
    (a) With the reference image, the model retrieves the annotated target occurrence at $[129.00, 132.00]$\,s and localizes the intended player at both endpoints (VRef Score: 94.93).
    (b) When the image is replaced with its detailed textual description, the model instead selects an earlier segment containing a different player at $[63.00, 66.00]$\,s; despite spatial overlap of the lineup slots, disjoint temporal prediction yields 0.00 VRef Score.
    }
    \label{fig:visual_reference_case}
\end{figure}

To show how visual references help resolve ambiguity in target identification, we examine a qualitative case on a video containing multiple football players wearing red kits.
As shown in Fig.~\ref{fig:visual_reference_case}, we evaluate the same VRef-STG-9B model with the video and event query fixed, changing only how the target player is specified.

In the image-reference setting (top), the model receives an external photograph of the target player wearing a red No.~7 jersey.
In the text-reference setting (bottom), this photograph is replaced with a detailed caption beginning with ``A person wearing a long-sleeved red soccer jersey with a white number 7 on the chest,'' which further describes the chest logos, collar trim, armband, hairstyle, and footwear.
Thus, the input shifts from directly showing the intended individual to specifying that individual through textual appearance attributes.

With the image reference, VRef-STG-9B retrieves the annotated segment at $[129.00, 132.00]$\,s and correctly localizes the intended player at both endpoints, achieving a VRef Score of 94.93.
With the caption, it instead selects an earlier segment at $[63.00, 66.00]$\,s containing a different player in a red kit.
Although the two players occupy similar positions in the lineup display---yielding nominal endpoint-box IoUs of 90.44 and 85.18 against the ground-truth coordinates---the predicted and annotated temporal intervals do not overlap, resulting in 0.00 for both JGS and the VRef Score.
Despite retaining fine-grained details such as the jersey number and armband, the textual description alone is insufficient for reliable instance selection in this example.
In contrast, the visual reference provides direct appearance cues that allow the model to distinguish the intended individual among similarly dressed players.

\Needspace{5\baselineskip}
\section{Extended Related Work}
\label{appendix:extended_related_work}

Region-level models can identify objects from point or box prompts~\citep{lin2025draw,lin2025perceive}, and MR-MLLM integrates a visual perception model for fine-grained recognition~\citep{wang2024mr}.
Our pipeline uses LocateAnything~\citep{wang2026locateanything} to supply missing boxes, and MAVIS~\citep{zhang2025mavis} automates data construction for mathematical visual instruction tuning.
Single-step generation via velocity distillation~\citep{guo2026two} could reduce external-reference synthesis cost for VRef-STG-55K.

VRef-STG-Bench complements evaluations of instruction following in text-to-image generation~\citep{wei2026tiif}, world modeling in text-to-video generation~\citep{wang2025videoverse}, generative fluid intelligence~\citep{an2026genius}, and multimodal video grounding~\citep{liu2026omnicompass}.
Other work on multimodal post-training compares preference optimization and reinforcement learning for image generation~\citep{tong2025delving}, applies reinforcement learning to photo retouching~\citep{liu2026aura}, and studies how to initialize vision--language--action policies from pretrained VLMs~\citep{lin2026rethinking}.
Work on resource-constrained models explores which frames to retain under a fixed budget~\citep{xu2026viewcraft} and how on-device models learn from larger cloud models~\citep{wang2024cloud}.

%% file: tabs/conditional_diagnostics.tex
\begingroup
\small
\setlength{\tabcolsep}{3pt}
\renewcommand{\arraystretch}{1.12}
\begin{tabular*}{\linewidth}{@{\extracolsep{\fill}}lrrrr@{}}
\toprule
\textbf{Model} & \textbf{Pos. valid / 325} & \textbf{VRef Score} & \textbf{Neg. valid / 325} & \textbf{Neg Acc} \\
\midrule
GPT-5.5 & 302 & 35.18 & 305 & 97.38 \\
GPT-5.6-Luna & 313 & 36.58 & 312 & 93.59 \\
GPT-5.6-Terra & 323 & 34.27 & 324 & 99.07 \\
GPT-5.6-Sol & 317 & 37.06 & 319 & 92.79 \\
Gemini-3.1-Pro-Preview & 324 & 41.29 & 324 & 98.77 \\
Gemini-3.8-Flash & 324 & 45.42 & 324 & 100.00 \\
Qwen3.8-Max & 298 & 45.32 & 317 & 100.00 \\
Qwen3.8-Flash & 325 & 47.50 & 325 & 99.38 \\
Qwen3-VL-8B-Instruct & 166 & 10.82 & 324 & 100.00 \\
Qwen3.5-4B & 316 & 30.28 & 321 & 90.97 \\
Qwen3.5-9B & 290 & 35.36 & 311 & 90.68 \\
Qwen3.6-35B-A3B & 318 & 36.93 & 325 & 99.69 \\
Qwen3.8-27B & 241 & 43.29 & 295 & 92.20 \\
Gemma-4-31B-it & 313 & 34.42 & 308 & 97.08 \\
TimeLens-8B & $325^{*}$ & -- & $320^{*}$ & 17.50 \\
LLaVA-ST-Qwen2-7B & 325 & 17.62 & 325 & 0.00 \\
\midrule
\textbf{VRef-STG-8B} & 325 & 45.14 & 325 & 100.00 \\
\textbf{VRef-STG-9B} & 325 & 47.58 & 325 & 99.69 \\
\bottomrule
\end{tabular*}
\par\vspace{2pt}
\noindent\parbox{\linewidth}{\footnotesize
$^{*}$TimeLens only has TG output.
}
\endgroup

%% file: sec/appendix_evaluation_prompts.tex
\tcbset{vrefevalbox/.style={
  colframe=vclablinestrong,
  colback=vclabbgsoft,
  coltitle=black,
  colbacktitle=vclabbgalt,
  fonttitle=\small\bfseries,
  fontupper=\small,
  boxrule=0.6pt,
  arc=1.5mm,
  left=5pt,right=5pt,top=2.5pt,bottom=2.5pt,
  before skip=2.5pt,after skip=2.5pt
}}
\lstdefinestyle{vrefevaltext}{
  basicstyle=\scriptsize\ttfamily,
  columns=fullflexible,
  keepspaces=true,
  showstringspaces=false,
  breaklines=true,
  breakatwhitespace=false,
  breakindent=0pt,
  aboveskip=1.5pt,
  belowskip=1.5pt,
  frame=none,
  numbers=none,
  language={},
  keywordstyle={},
  commentstyle={},
  stringstyle={}
}

\subsection{Evaluation Prompts}
\label{appendix:prompt_and_adaptations}
\label{appendix:evaluation_prompts}
Because the evaluated models differ in their native input interfaces and output conventions, we tailor the prompt templates and inference protocols across three model categories, as detailed below.

\vspace{+1mm}
\noindent
\textbf{VRef-STG models and corresponding ablations.}
Since our VRef-STG models and all ablation variants are natively trained to align with the task's structured output space---directly predicting either the temporal--spatial endpoint JSON or the canonical no-match rejection response---they do not require complex prompt engineering at test time.
We therefore evaluate them directly using the original user query alongside the video and reference image, without appending any additional baseline formatting instructions or output-schema suffixes.

\vspace{+1mm}
\noindent
\textbf{Generalist VLM baselines.}
For open-source baselines (the Qwen and Gemma families), we use the default system message \texttt{You are a helpful assistant} and append a formatting instruction suffix to the original query.
As shown in Tab.~\ref{tab:vref_prompt_local}, this suffix specifies the required endpoint JSON schema (covering both TG and SG) as well as the exact canonical no-match response, with inputs fed in the order of video, reference image, and text query.
Additionally, Qwen3.5-4B, Qwen3.5-9B, and Qwen3.6-35B-A3B employ a decoding syntax constraint restricting outputs to either a valid endpoint structure or the canonical no-match sentence, and thinking mode is disabled wherever exposed by the interface.

\begin{table}[b]
\centering
\begin{tcolorbox}[vrefevalbox,title={Original query: one benchmark example}]
\begin{lstlisting}[style=vrefevaltext]
Identify the start and end timestamps in the video where the person shown in the reference image appears. Then report the bbox_2d of that same person for the start frame and end frame only. Return exactly one JSON object with keys timestamp and bbox_2d. Use 'mm:ss.ff' for the two timestamps and [0,1000] coordinates for both boxes.
\end{lstlisting}
\end{tcolorbox}
\begin{tcolorbox}[vrefevalbox,title={General-purpose open-source baselines}]
\textbf{System message}
\begin{lstlisting}[style=vrefevaltext]
You are a helpful assistant.
\end{lstlisting}
\textbf{User text: original query followed by the formatting suffix}
\begin{lstlisting}[style=vrefevaltext]
{benchmark_query}
Reply with ONLY the requested JSON object and no markdown, analysis, or code fence. Format example: {"timestamp":["00:01.00","00:03.50"],"bbox_2d":[[10,20,300,400],[15,25,310,410]]}. If no matching target is present, reply exactly: No matching query target is present in the video.
\end{lstlisting}
\end{tcolorbox}
\caption{\textbf{Native-query and format-assisted evaluation prompts.} Our trained VRef-STG models use the original per-example query. General-purpose open-source baselines append the displayed suffix after one newline.}
\label{tab:vref_prompt_local}
\end{table}

For proprietary models, explicit timestamp text is placed immediately before each sampled frame, and the system and user instructions in Tab.~\ref{tab:vref_prompt_api} specify how to interpret these interleaved inputs and serialize the final answer.
The same base template is shared across all evaluated frame budgets, while Qwen3.8-Max additionally receives the tailored instruction in Tab.~\ref{tab:vref_prompt_max} with thinking mode disabled.

\begin{table}[t]
\centering
\begin{tcolorbox}[vrefevalbox,title={API models: base prompt}]
\textbf{System message}
\begin{lstlisting}[style=vrefevaltext]
You are a precise video temporal and spatial grounding assistant. Follow the requested final-answer contract exactly.
\end{lstlisting}
\textbf{User text, following the timestamped frames and reference image}
\begin{lstlisting}[style=vrefevaltext]
You are given a video with multiple frames. The numbers before each video frame indicate its sampling timestamp (in seconds).

{benchmark_query}

Treat the preceding timestamped images, in order, as frames sampled from one video. Use the separate reference image only to identify the query target.
If the target is present, answer with exactly one JSON object and nothing else: {"timestamp":["mm:ss.ff","mm:ss.ff"],"bbox_2d":[[x1,y1,x2,y2],[x1,y1,x2,y2]]}. The timestamps are the event start and end, and the boxes locate the same target at those two endpoints. Coordinates must be numeric, ordered x1< x2 and y1< y2, and normalized to [0,1000].
If the target is absent, answer with exactly this sentence and nothing else: No matching query target is present in the video.
Do not output analysis, Markdown, code fences, labels, or any additional keys or text.
For a PRESENT answer, start must be strictly earlier than end. If the target is visible in only one sampled frame, use adjacent displayed timestamps to form a non-zero interval. Every box must have positive width and height.
FINAL SERIALIZATION CHECK (perform silently): output plain text, not Markdown. A backtick character anywhere makes the answer invalid. For PRESENT, the first byte must be { and the last byte must be }. For ABSENT, the first byte must be N and the last byte must be the final period of the exact no-match sentence. Emit no characters before or after that answer.
\end{lstlisting}
\end{tcolorbox}
\caption{\textbf{Base evaluation prompt for API models.} \texttt{\{benchmark\_\allowbreak query\}} is replaced by the original query. Each video-frame timestamp precedes its corresponding image; the reference image follows the video frames.}
\label{tab:vref_prompt_api}
\end{table}

\begin{table}[t]
\centering
\begin{tcolorbox}[vrefevalbox,title={Qwen3.8-Max: additional instruction}]
\begin{lstlisting}[style=vrefevaltext]
IMPORTANT: reasoning is disabled for this request. Do not write analysis, deliberation, candidate answers, or explanations. Return exactly one final JSON object or the exact no-match sentence as your entire response. For a present target, bbox_2d must be exactly a list containing two flat four-number lists: [[x1,y1,x2,y2],[x1,y1,x2,y2]]. Do not nest the second box; never write [[x1,y1,x2,y2],[[x1,y1,x2,y2]]]. Copy this valid shape exactly, replacing only values: {"timestamp":["00:01.00","00:02.00"],"bbox_2d":[[1,2,3,4],[5,6,7,8]]}.
\end{lstlisting}
\end{tcolorbox}
\caption{\textbf{Additional instruction for Qwen3.8-Max.} This instruction is appended to the base API user text after a blank line. Thinking is separately disabled in the request configuration.}
\label{tab:vref_prompt_max}
\end{table}

\noindent\textbf{For grounding-specialist models.}
To respect the native input--output formats of specialized grounding baselines, we adapt their evaluation protocols using the templates in Tab.~\ref{tab:vref_prompt_specialists}.
Specifically, TimeLens-8B receives the reference image and timestamped video frames, and is prompted to return either a temporal interval in its native textual format (from which we directly compute temporal IoU) or the canonical no-match response.
For LLaVA-ST-Qwen2-7B, whose evaluated STVG interface cannot jointly process an independent reference image and a video within a single turn, we adopt a two-stage caption-based adaptation: the same model first describes the reference target's appearance in one short sentence (capped at 80 tokens), and then grounds the target event in the video using that generated description (capped at 512 tokens).
In the second stage, the event query is adapted from the original query by replacing the phrase \texttt{shown in the reference image} with \texttt{matching that reference description}.

\begin{table}[t]
\centering
\begin{tcolorbox}[vrefevalbox,title={TimeLens-8B: temporal grounding}]
\begin{lstlisting}[style=vrefevaltext]
The separate reference image identifies the exact target. In the video, find the visual event in which {event}. If the reference target or event is absent, reply exactly: No matching query target is present in the video. Otherwise use the format: The event happens in <start time> - <end time> seconds.
\end{lstlisting}
\end{tcolorbox}
\begin{tcolorbox}[vrefevalbox,title={LLaVA-ST-Qwen2-7B: description-mediated grounding}]
\textbf{Stage 1: reference-image description}
\begin{lstlisting}[style=vrefevaltext]
Describe the visual appearance of the {kind} in this image in one short sentence.
\end{lstlisting}
\textbf{Stage 2: video grounding}
\begin{lstlisting}[style=vrefevaltext]
The reference target looks like this: {description} At which time interval in the video can we see {event}? Please first give the timestamps, and then give the spatial bounding box corresponding to each timestamp in the time period. If no matching target or event is present, reply exactly: No matching query target is present in the video.
\end{lstlisting}
\end{tcolorbox}
\caption{\textbf{Evaluation prompts for specialist grounding models.} \texttt{\{event\}} denotes the event extracted from the original query. For LLaVA-ST, \texttt{\{kind\}} denotes the target category and \texttt{\{description\}} is generated from the reference image in Stage~1. TimeLens receives both reference image and video; LLaVA-ST receives the reference image in Stage~1 and the video with the description in Stage~2.}
\label{tab:vref_prompt_specialists}
\end{table}

%% file: tabs/reference_design.tex
\begingroup
\small
\setlength{\tabcolsep}{3pt}
\renewcommand{\arraystretch}{1.15}

\begin{tabular*}{\linewidth}{@{\extracolsep{\fill}}llrrrr@{}}
\toprule
\textbf{Model / training}
& \textbf{Evaluation reference}
& \textbf{TG}
& \textbf{BBox Avg}
& \textbf{JGS}
& \textbf{VRef Score} \\
\midrule

Qwen3-VL-8B (image-conditioned SFT)
& Image
& 50.17
& 50.96
& 27.74
& 43.44 \\

Qwen3-VL-8B (image-conditioned SFT)
& Caption
& \refdrop{42.61}{7.56}
& \refdrop{44.43}{6.53}
& \refdrop{22.24}{5.50}
& \refdrop{36.50}{6.94} \\

Qwen3-VL-8B (caption-conditioned SFT)
& Caption
& \refdrop{43.62}{6.55}
& \refdrop{45.54}{5.42}
& \refdrop{22.78}{4.97}
& \refdrop{37.37}{6.08} \\

\midrule

\textbf{VRef-STG-8B}
& Image
& 51.90
& 52.72
& 29.37
& 45.14 \\

\textbf{VRef-STG-8B}
& Caption
& \refdrop{45.07}{6.83}
& \refdrop{46.53}{6.19}
& \refdrop{24.51}{4.86}
& \refdrop{38.90}{6.24} \\

\midrule

\textbf{VRef-STG-9B}
& Image
& 54.87
& 51.35
& 30.57
& 47.58 \\

\textbf{VRef-STG-9B}
& Caption
& \refdrop{46.21}{8.66}
& \refdrop{44.64}{6.72}
& \refdrop{24.34}{6.23}
& \refdrop{39.65}{7.93} \\

\bottomrule
\end{tabular*}
\endgroup